\documentclass{article} %
\usepackage{iclr2027_conference,times}

\usepackage{amsmath,amsfonts,bm}

\def\eqref#1{equation~\ref{#1}}

\def\1{\bm{1}}

\DeclareMathAlphabet{\mathsfit}{\encodingdefault}{\sfdefault}{m}{sl}
\SetMathAlphabet{\mathsfit}{bold}{\encodingdefault}{\sfdefault}{bx}{n}

\usepackage{graphicx}
\graphicspath{{figs/}}
\usepackage{hyperref}
\usepackage{url}

\usepackage{booktabs}
\usepackage{multirow}
\usepackage{graphicx}
\usepackage{xcolor}
\usepackage{colortbl}
\usepackage{enumitem}

\usepackage{wrapfig}

\definecolor{bestred}{RGB}{255,200,200}
\definecolor{secondorange}{RGB}{255,220,170}
\definecolor{thirdyellow}{RGB}{255,245,180}
\usepackage{amssymb}
\usepackage{caption}
\usepackage{booktabs,multirow,tabularx,subcaption}
\usepackage{array}

\definecolor{blue}{rgb}{0.290,0.565,0.886}      %
\definecolor{sky}{rgb}{0.490,0.725,0.965}       %
\definecolor{cyan}{rgb}{0.235,0.737,0.765}      %
\definecolor{teal}{rgb}{0.165,0.682,0.620}      %
\definecolor{green}{rgb}{0.298,0.722,0.439}     %
\definecolor{lime}{rgb}{0.647,0.839,0.290}      %
\definecolor{yellow}{rgb}{0.949,0.788,0.298}    %
\definecolor{amber}{rgb}{0.961,0.651,0.137}     %
\definecolor{orange}{rgb}{0.941,0.541,0.294}    %
\definecolor{coral}{rgb}{0.910,0.427,0.463}     %
\definecolor{red}{rgb}{0.878,0.333,0.380}       %
\definecolor{magenta}{rgb}{0.769,0.353,0.682}   %
\definecolor{purple}{rgb}{0.557,0.404,0.816}    %
\definecolor{darkgray}{rgb}{0.294,0.333,0.388}  %
\definecolor{gray}{rgb}{0.604,0.627,0.651}      %
\definecolor{lightgray}{rgb}{0.898,0.906,0.922} %
\definecolor{sand}{rgb}{0.906,0.843,0.694}      %

\title{AeroGround:  Language Grounding in Large-Scale Aerial Gaussian Scenes} %

\author{%
Yuxiang Zhong\quad Yushan Liu\quad Quanzhi Kong\quad
Qirui Huang\quad Jun Wei\quad Hui Huang\thanks{Corresponding author: Hui Huang (hhzhiyan@gmail.com)}\\[3pt]
\multicolumn{1}{c}{Guangdong Provincial Key Laboratory of Visual Media and Multidimensional Intelligence}\\
\multicolumn{1}{c}{College of Computer Science and Software Engineering, Shenzhen University, China}%
}

\iclrfinalcopy %

\begin{document}
\maketitle
\lhead{Preprint}

\begin{abstract}

Grounding natural-language queries in large-scale aerial 3D scenes requires distinguishing visually similar structures and estimating their 3D support. Large viewpoint changes and incomplete observations make both tasks challenging. We present \textbf{AeroGround}, a query-time framework that couples active view exploration with evidence-guided structural refinement. Active Query-guided View Exploration (AQVE) maintains competing cross-view target hypotheses and selects informative views to resolve ambiguity.
It associates observations across views and accumulates visibility-aware positive and negative evidence to guide subsequent exploration.
Evidence-Guided Structural Refinement (ESR) consolidates reliable foreground and background observations into Gaussian-level target posteriors and combines them with local geometric consistency to recover missing support while suppressing foreground leakage. AeroGround operates directly on standard 3D Gaussian Splatting  without scene-specific semantic feature optimization or storage.
We also introduce AeroRef3D, a benchmark covering spatial--attribute, commonsense, functional, and hypothetical queries with zero-to-many targets across six aerial scenes. Experiments show that AeroGround substantially outperforms the evaluated baselines on AeroRef3D and achieves competitive results on two aerial open-vocabulary segmentation benchmarks.

\end{abstract}

\section{Introduction}
\label{sec:introduction}
Large-scale 3D reconstructions from UAV imagery support applications such as urban planning, infrastructure inspection, asset management, and digital twins~\citep{hu2021towards,yang2023urbanbis,zhang2024aeriallifting}. Beyond reconstructing geometry and appearance, interacting with these scenes often requires locating specific objects from free-form descriptions and recovering their 3D extent. For example, a user may ask for ``the blue-roofed building beside the playground,'' all structures satisfying a functional description, or whether a specified target exists. We study this problem as language-guided grounding in large-scale aerial Gaussian scenes, where a query may refer to zero, one, or multiple targets.

Language-aware 3D Gaussian representations support semantic retrieval by connecting pretrained vision-language features to scene geometry~\citep{shi2024legaussians,qin2024langsplat}. Instance-aware representations further organize Gaussians into coherent objects~\citep{ye2024gaussiangrouping,zhu2025unifiedlift}. Recent grounding methods extend these capabilities through spatial-relation modeling and multimodal reasoning over scene observations~\citep{he2025refersplat,xie2026relags, liu2025reasongrounder,shi2026realm}. Together with advances in aerial semantic understanding~\citep{zhang2024aeriallifting,wang2026idsplat}, these methods provide useful foundations for language interaction. However, aerial grounding still requires determining which observations can distinguish competing targets and how incomplete observations should constrain the target's 3D support.

Two challenges are particularly important.
\emph{First, target identity can remain ambiguous across views.}
Similar buildings and repetitive layouts often produce multiple plausible
candidates for the same description. Broad views provide spatial context but may obscure discriminative appearance details, whereas close-up views may omit the reference objects
needed to interpret spatial relations. Scene coverage alone therefore does not guarantee that the observed views can distinguish competing candidates.
Moreover, a missing detection may result from occlusion rather than the
absence of a matching target. 
\emph{Second, identifying the correct target does not guarantee accurate and spatially consistent 3D support.}
Occlusion and inconsistent 2D predictions can lead to missing regions
and foreground leakage. Uniform expansion may recover gaps in compact buildings, but can also
merge nearby objects or distort thin and open structures. Effective refinement must therefore account for both observation reliability and target structure.

We propose \textbf{AeroGround}, which couples active target disambiguation
with evidence-guided 3D support refinement over a standard 3D Gaussian scene.
Active Query-guided View Exploration (AQVE) retrieves and verifies
query-relevant observations, lifts accepted masks into 3D, and organizes
geometrically consistent observations into competing target hypotheses.
The hypotheses accumulate visibility-aware positive and negative evidence,
which in turn guides the acquisition of new informative views.
Once the evidence stabilizes, evidence-based selection produces the initial
Gaussian support.
Evidence-Guided Structural Refinement (ESR) then consolidates
accepted foreground and background observations into Gaussian-level target
posteriors. It further combines the fused positive and negative evidence with local geometric consistency to recover missing support and suppress unsupported
foreground regions.

To evaluate language-guided grounding in aerial scenes, we introduce AeroRef3D, comprising UrbanBIS-Ref and GauU-Ref across six large-scale aerial scenes, with queries covering zero, single, and
multiple targets.

Our contributions are threefold:
\begin{itemize}[leftmargin=*]
    \item \textbf{Framework.} We present AeroGround, a query-time framework for target disambiguation and 3D support refinement in standard 3DGS scenes.
    \item \textbf{Method.} We propose AQVE to resolve competing target hypotheses through hypothesis-guided, visibility-aware evidence acquisition, and ESR to improve the spatial coverage of target support by fusing multi-view foreground and background evidence with local geometric constraints.
    \item \textbf{Benchmark.} We introduce AeroRef3D, a benchmark covering four reasoning types and zero-to-many targets across six aerial scenes, and demonstrate competitive performance on both aerial grounding and open-vocabulary segmentation.
\end{itemize}

\begin{figure*}[t]
    \centering
    \includegraphics[width=\textwidth]{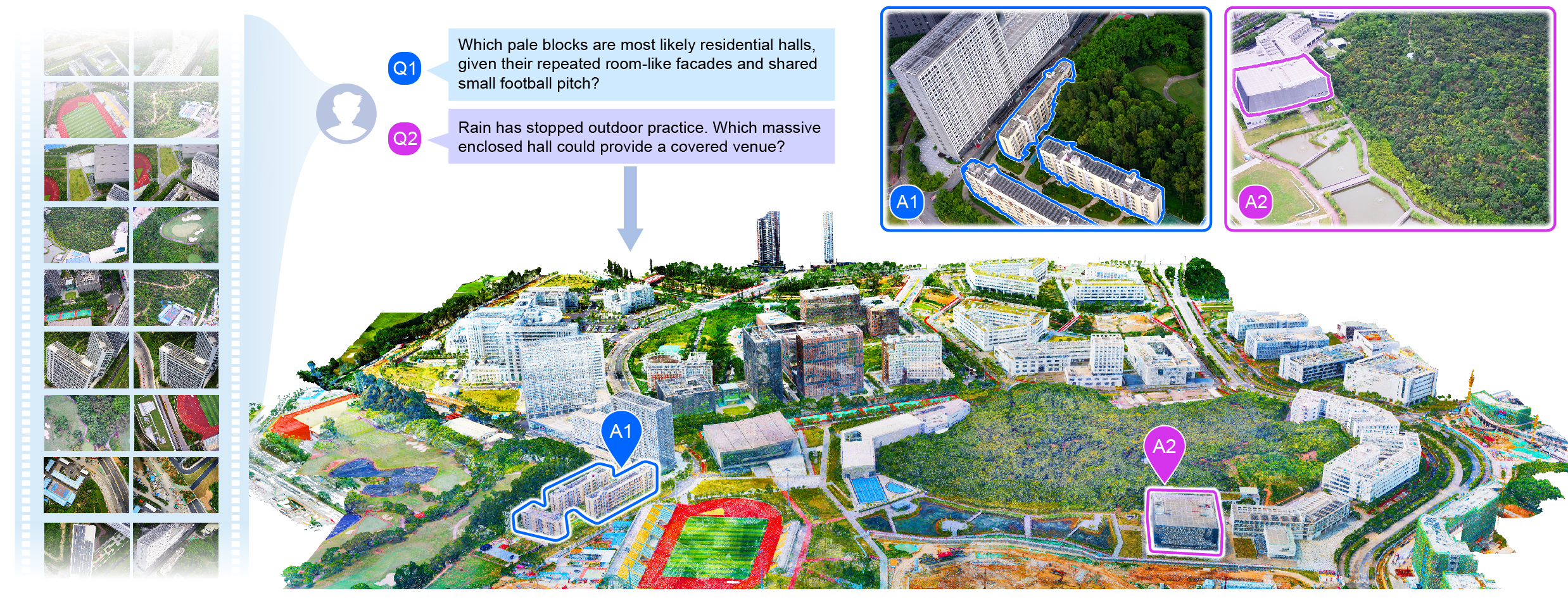}
    \caption{
We propose \textbf{AeroGround}, an MLLM-agent framework for language-guided 3D grounding in large-scale aerial scenes.
}
    \label{fig:teaser}
\end{figure*}

\section{Related Work}
\label{sec:related_work}

\textbf{Semantic and Instance Gaussian Representations.}
Recent work extends 3D Gaussian Splatting beyond appearance reconstruction
by attaching semantic or instance information to Gaussian primitives.
Language-aware methods lift features from pretrained vision-language models
into 3D for open-vocabulary retrieval and segmentation
~\citep{shi2024legaussians,qin2024langsplat,zhou2024feature3dgs}.
Instance-oriented approaches further organize Gaussians through mask lifting,
identity learning, affinity modeling, or object-level codebooks
~\citep{ye2024gaussiangrouping,lyu2024gaga,cen2025saga,wu2024opengaussian,
li2025instancegaussian,wang2025ag2aussian,zhu2025unifiedlift}.
Cross-view descriptor aggregation and interactions between instance and
language fields further improve semantic consistency across observations
~\citep{cen2025laga,zhu2025cos3d}.
GaussianCut instead refines coarse multi-view segmentations through graph-cut
optimization over Gaussian primitives~\citep{jain2024gaussiancut}.
These approaches primarily build  semantic or instance representations
for open-vocabulary retrieval and segmentation, rather than reasoning over
complex language queries at inference time. AeroGround instead constructs query-specific Gaussian support directly from
multi-view observations and refines it without scene-specific semantic feature
optimization.

\textbf{3D Language Grounding and Multi-View Reasoning.}
3D grounding maps natural-language descriptions to scene objects, from
single-target referring in ScanRefer~\citep{chen2020scanrefer} to zero-,
single-, and multi-target grounding in Multi3DRefer
~\citep{zhang2023multi3drefer}.
In Gaussian scenes, ReferSplat models spatially aware language--Gaussian
interactions~\citep{he2025refersplat}, while ReLaGS incorporates hierarchical
semantics and explicit object relations~\citep{xie2026relags}.
Recent MLLM-based methods further exploit scene observations for complex
reasoning: ReasonGrounder infers a target and retrieves a top-down view
~\citep{liu2025reasongrounder}; REALM aggregates global observations and
refines grounding through local views~\citep{shi2026realm}; ZeroSplat combines
geometric keyframes with language-derived spatial anchors
~\citep{ding2026zerosplat}; and SplatReasoner retrieves and synthesizes
query-conditioned views~\citep{kim2026splatreasoner}.
These methods advance multi-view reasoning, but do not explicitly maintain
competing cross-view target hypotheses to drive sequential evidence acquisition.
AQVE instead associates observations into competing hypotheses, accumulates
visibility-aware positive and negative evidence, and uses the evolving
hypotheses to acquire informative views until the evidence stabilizes or the
view budget is exhausted.

\textbf{Aerial 3D Scene Understanding.}
Aerial 3D understanding introduces additional challenges from large spatial
coverage, oblique viewpoints, scale variation, and repeated urban structures.
Aerial Lifting transfers semantic and building-instance labels into urban
neural radiance fields while addressing scale variation and cross-view
inconsistency~\citep{zhang2024aeriallifting}.
ID-Splat associates object identities across aerial images and propagates
semantic labels through Gaussian representations~\citep{wang2026idsplat}.
DiLEGS reduces the cost of large-scene language-field construction by
decoupling semantic learning from photometric reconstruction and improving
cross-view mask consistency~\citep{li2026dilegs}.
These works establish strong foundations for semantic and instance
understanding in large aerial scenes, but primarily target category-level
recognition, object association, or language-field construction.
AeroGround instead addresses free-form language grounding, where visually
similar candidates require cross-view target disambiguation and incomplete
observations can leave the resulting 3D support fragmented or contaminated.
These challenges are addressed through active evidence acquisition and
evidence-guided 3D support refinement.

\section{Methodology}

\subsection{Overview}
Given a reconstructed 3D Gaussian scene $\mathcal{G}$ with its calibrated multi-view images $\mathcal{V}$,
we take a natural-language query $q$ as input and aim to identify the corresponding regions in the 3D scene.
Here, the 3D scene is represented by $N$ Gaussians, $\mathcal{G}=\{(\boldsymbol{\mu}_i,\boldsymbol{\Sigma}_i,\alpha_i,\mathbf{c}_i)\}_{i=1}^{N}$~\citep{kerbl3Dgaussians}, reconstructed from the calibrated observations $\mathcal{V}=\{(I_v,\pi_v)\}_{v=1}^{V}$, where $I_v$ and $\pi_v$ denote an aerial image and its camera parameters, respectively.
The input $q$ describes the target objects or regions, and the output $\mathbf{s}_q\in[0,1]^N$ assigns a membership score to each Gaussian for language grounding.

Our \emph{AeroGround} decomposes this task into two stages:
(1) \textbf{target disambiguation}, which determines which candidate regions
satisfy the query under ambiguous multi-view observations, and
(2) \textbf{3D support refinement}, which improves the spatial coverage
and consistency of Gaussian support for the selected targets.
In the first stage, the key challenge is to distinguish the intended target
from visually similar candidates when relevant evidence is distributed across
multiple views.
\textbf{Active Query-guided View Exploration (AQVE)} first retrieves and
verifies query-relevant observations and lifts accepted masks into 3D.
Geometrically consistent observations are organized into competing target
hypotheses, whose accumulated evidence guides the acquisition of new
informative views under a bounded view budget.
Evidence-based selection then produces the initial Gaussian support
$\mathbf{s}_q^0$.
Starting from this support, the second stage addresses residual incompleteness
and foreground leakage.
\textbf{Evidence-Guided Structural Refinement (ESR)} first consolidates
multi-view foreground and background evidence into Gaussian-level target
posteriors, and then incorporates local geometric consistency to recover
missing support while suppressing unsupported foreground regions.

\begin{figure*}[t]
    \centering
    \includegraphics[width=1\textwidth]{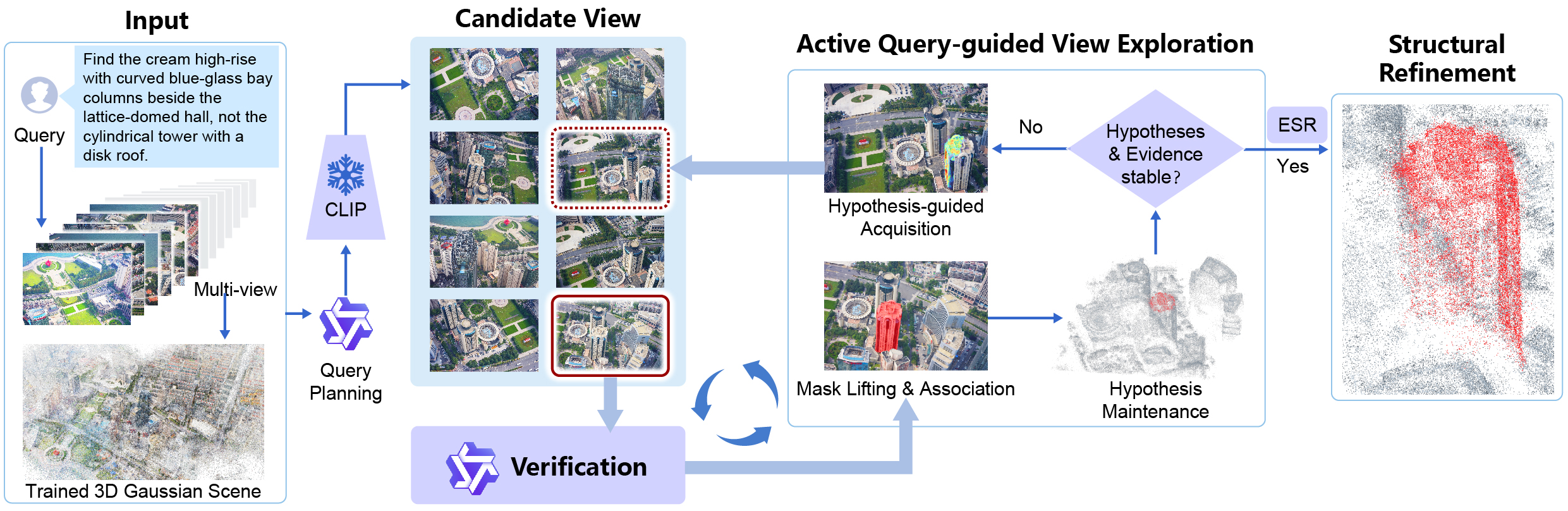}
    \caption{
Overview of \textbf{AeroGround}.
Given a language query and a pretrained aerial 3D Gaussian scene,
query planning and CLIP construct a query-conditioned candidate-view pool.
AQVE iteratively verifies observations, lifts accepted masks into 3D,
maintains competing cross-view target hypotheses, and uses the accumulated
evidence to guide subsequent view acquisition.
Once the hypotheses and evidence stabilize, the retained hypotheses form the
initial Gaussian support, which is further refined by ESR.
}
    \label{fig:method_vis}
\end{figure*}

\subsection{Active Query-guided View Exploration}
\label{sec:aqve}

AQVE resolves target ambiguity through an iterative observation--hypothesis
reasoning process.
It first retrieves and verifies query-relevant observations and lifts
accepted 2D masks to Gaussian support, providing a common 3D basis for
cross-view association.
Geometrically consistent observations are then organized into competing
target hypotheses, which accumulate visibility-aware positive and negative
evidence.
The current hypotheses guide the acquisition of new informative views, and
this hypothesis-update and view-selection loop continues until the evidence
stabilizes or the exploration budget is exhausted.
Finally, evidence-based selection retains sufficiently supported hypotheses
and produces the initial Gaussian support for ESR.

\paragraph{Query-conditioned acquisition.}
An MLLM interprets $q$ into a canonical target description, target attributes, reference landmarks, spatial constraints, and likely confusers. It also predicts a coarse topology descriptor used during ESR posterior fusion. These complementary cues are used by CLIP~\citep{radford2021learning} to score candidate views through multi-scale image-region similarities and construct a query-conditioned view pool. For each acquired view, the MLLM verifies the complete query and produces image-conditioned localization. SAM~3~\citep{carion2025sam3segmentconcepts} converts each accepted localization into a 2D mask.

\paragraph{Mask lifting.}
Each accepted 2D mask $M_a$ defines an anchor $a$ in its source view $v_a$. Let $w_{v_a,i}(\mathbf{x})$ denote the alpha-compositing contribution of Gaussian $i$ to pixel $\mathbf{x}$. We compute its in-mask and total visible contributions as
\begin{equation}
C_{ai}^{\mathrm{in}}
=
\sum_{\mathbf{x}}M_a(\mathbf{x})w_{v_a,i}(\mathbf{x}),
\qquad
C_{ai}^{\mathrm{all}}
=
\sum_{\mathbf{x}}w_{v_a,i}(\mathbf{x}).
\label{eq:gaussian_mask_contribution}
\end{equation}

We use two complementary quantities. The foreground ratio $r_{ai}=C_{ai}^{\mathrm{in}}/(C_{ai}^{\mathrm{all}}+\epsilon)$ measures how much of the visible Gaussian contribution falls inside the mask. The relative mass $m_{ai}=\min(1,C_{ai}^{\mathrm{in}}/(z_a+\epsilon))$
measures whether this contribution is sufficiently strong, where $z_a$ is the $99.5$th percentile of the positive in-mask contributions for anchor $a$. The lifted support is then
\begin{equation}
s_i^a =
\begin{cases}
r_{ai}\sqrt{m_{ai}},
& r_{ai}\geq\eta_r \ \text{and}\ m_{ai}\geq\eta_m,\\
0, & \text{otherwise},
\end{cases}
\label{eq:anchor_lifting}
\end{equation}
where $\eta_r$ and $\eta_m$ are fixed thresholds. The foreground-ratio test suppresses Gaussians that mainly explain pixels outside the target, while the relative-mass test removes negligible or unstable contributions. The Gaussian parameters remain fixed, and no semantic features are trained or stored. The resulting support $\mathbf{s}^{a}\in[0,1]^N$ can be rendered into other views to associate observations of the same candidate across viewpoints.

\paragraph{Hypothesis maintenance.}

\begin{wrapfigure}{r}{0.48\textwidth}
    \vspace{-6pt}
    \centering
    \includegraphics[width=\linewidth]{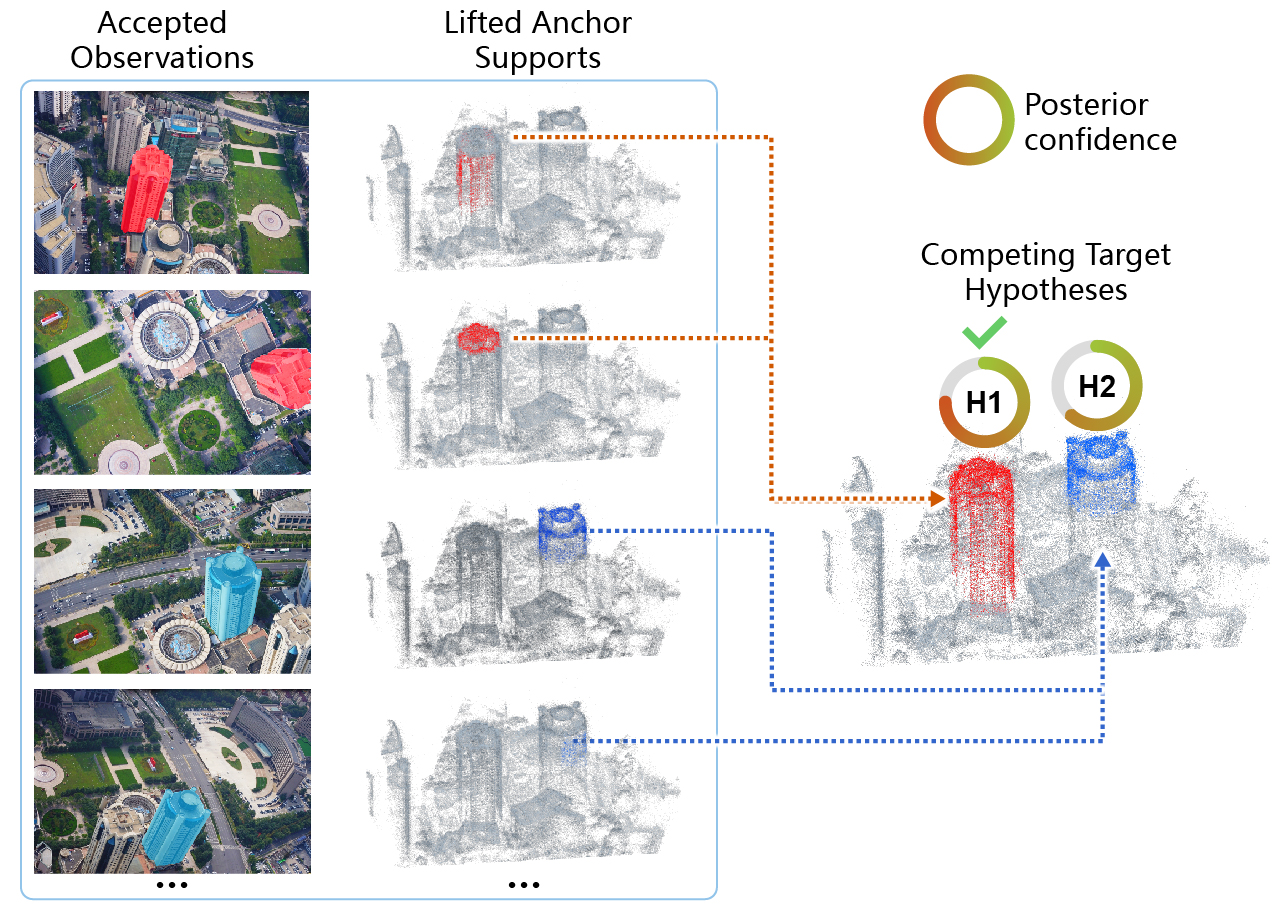}
    \caption{
    Cross-view hypothesis maintenance.
    Lifted anchors are associated into competing hypotheses,
    with accumulated evidence determining posterior confidence.
    }
    \label{fig:hypothesis_maintenance}
    \vspace{-6pt}
\end{wrapfigure}
To associate target observations across views, we construct a projection graph
over the lifted anchors.
Two anchors are connected when their masks exhibit sufficient agreement under
bidirectional cross-view projection, and geometrically consistent anchors are
incrementally grouped into target hypotheses.
Each hypothesis $h$ maintains positive and negative evidence $(P_h,N_h)$,
initialized to $(1,1)$, with posterior confidence
$p_h=P_h/(P_h+N_h)$.
After acquiring view $v$, the evidence is updated as
\begin{equation}
P_h\leftarrow P_h+\Delta_{vh}^{+},
\qquad
N_h\leftarrow N_h+\lambda_-\Delta_{vh}^{-}.
\label{eq:hypothesis_update}
\end{equation}
Here, $\Delta_{vh}^{+}$ aggregates confidence-weighted evidence from newly
associated anchors.
Negative evidence $\Delta_{vh}^{-}$ is admitted only when no matching target
is detected and the  3D hypothesis is expected to be sufficiently
visible in view $v$.

\paragraph{Hypothesis-guided acquisition.} %
We score each remaining candidate view using up to $M$ maintained hypotheses. The base utility $U_{\mathrm{base}}(v)$ combines retrieval relevance, pose novelty, projected support, and view redundancy. The hypothesis utility $U_{\mathrm{hyp}}(v)$ favors views expected to reduce hypothesis uncertainty or reveal different competing hypotheses. We select
\begin{equation}
v^*=\arg\max_{v\in\mathcal{C}_{\mathrm{rem}}}
\left[(1-\lambda_{\mathrm{IG}})U_{\mathrm{base}}(v)
+\lambda_{\mathrm{IG}}U_{\mathrm{hyp}}(v)\right],
\label{eq:view_selection}
\end{equation}
where $\mathcal{C}_{\mathrm{rem}}$ contains the unobserved candidate views. Before any hypothesis is available, selection relies only on $U_{\mathrm{base}}$. AQVE uses a hard upper bound of $B$ verified views and terminates early when the retained hypothesis set and its evidence become stable. It requires one query-planning call and at most $B$ view-verification calls.

\paragraph{Evidence-based selection.}
At termination, hypotheses whose posterior confidence and associated observation support satisfy the fixed acceptance criteria are retained. Their accepted anchor supports are combined by a pointwise maximum $s_{q,i}^{0} = \max_{a\in\mathcal{A}_q}s_i^{a}$. Here $\mathcal{A}_q$ denotes anchors belonging to the retained hypotheses. If no hypothesis is retained, $\mathbf{s}_q^0=\mathbf{0}$. AQVE passes this initial support together with its acquired observations to ESR.

\subsection{Evidence-Guided Structural Refinement}
\label{sec:esr}
ESR refines the initial AQVE support in two successive steps. Gaussian posterior fusion first consolidates the accepted multi-view foreground and background observations into Gaussian-level target posteriors,
reducing the effect of noisy or conflicting observations. Signed geometric graph refinement then combines the fused positive and negative evidence with local geometric consistency to recover missing target support and suppress unsupported foreground leakage.

\paragraph{Gaussian posterior fusion.}
Let $\mathcal{V}_q$ denote the accepted observation views, with masks $\{M_v\}_{v\in\mathcal{V}_q}$.
Rendering contributions lift each mask into foreground evidence $e_{vi}^{+}\in[0,1]$ and reliable background evidence $e_{vi}^{-}\in[0,1]$ for Gaussian $i$. Background evidence excludes uncertain mask boundaries and is admitted only when the Gaussian is sufficiently visible.

Each retained AQVE hypothesis defines a target component $h$ for refinement. Let $\mathcal{V}_h\subseteq\mathcal{V}_q$ contain the accepted views used for component $h$.
Fusion uses view-level unions of accepted target masks. For readability, the component index is omitted from $e_{vi}^{+}$, $e_{vi}^{-}$, and $\rho_{vi}$. For each Gaussian observed in component $h$, we compute
\begin{equation}
\bar{p}_i^h =
\frac{
\sum_{v\in\mathcal{V}_h}
\omega_v \rho_{vi} e_{vi}^{+}
}{
\max\!\left(
\sum_{v\in\mathcal{V}_h}
\omega_v \rho_{vi}
\left(e_{vi}^{+}+e_{vi}^{-}\right),
\epsilon
\right)
}.
\label{eq:esr_posterior}
\end{equation}
Here, $\omega_v\geq0$ balances observation reliability across camera pose clusters. The robust weight $\rho_{vi}\in[0,1]$ downweights an observation when its local foreground assignment disagrees with the
current multi-view estimate. The constant $\epsilon>0$ ensures numerical stability.

For each retained target component, we select one representative observation to preserve reliable foreground and background evidence. The remaining uncertain probability mass is then completed using the multi-view estimate $\bar{p}_i^h$:
\begin{equation}
p_i^h =
e_{r_h i}^{+}
+
\left[
1-e_{r_h i}^{+}-e_{r_h i}^{-}
\right]_{+}
\bar{p}_i^h,
\label{eq:esr_anchor_commitment}
\end{equation}
where $r_h$ is the representative observation of component $h$, and $[x]_+=\max(x,0)$. For non-enclosed targets, additional positive observations may retain visible support absent from the representative view. For multiple retained components, fusion is performed independently within each component and the resulting posteriors are combined as $p_i =
\max_{h\in\mathcal{H}_q} p_i^h$, where $\mathcal{H}_q$ is the set of retained target components.

\paragraph{Signed geometric graph refinement.}
We construct a local $k$-nearest-neighbor graph from Gaussian positions
around the posterior support, where ``signed'' refers to the use of both
positive and negative observation evidence.
Spatial proximity defines graph connectivity and pairwise affinity, while
opacity and the fused positive and negative observations determine node
reliability. Reliable foreground and background Gaussians provide fixed foreground and background constraints. Uncertain and weakly supported Gaussians are grouped into mutable
components $\mathcal{C}_G$. The binary labels of these components are inferred by minimizing
\begin{equation}
E(\mathbf{y}) =
\sum_{c\in\mathcal{C}_G}\phi_c(y_c)
+
\lambda_g
\sum_{(c,d)\in\mathcal{E}_G}
W_{cd}|y_c-y_d|,
\label{eq:esr_graph_energy}
\end{equation}
where $y_c\in\{0,1\}$ denotes background or foreground. The unary costs are $\phi_c(0)=A_c^{+}$ and $\phi_c(1)=A_c^{-}$, where $A_c^{+}$ and $A_c^{-}$ aggregate foreground and background evidence,
respectively. $\mathcal{E}_G$ contains neighboring component pairs, $W_{cd}\geq0$ is their spatial affinity, and $\lambda_g$ controls pairwise consistency. We minimize this binary energy using graph cut ~\citep{kolmogorov2004energy}.

Graph-cut labels update the local Gaussian support using positive and negative multi-view evidence: supported foreground components are added, whereas weak foreground components contradicted by negative evidence are removed. Gaussians outside the mutable region retain their posterior values $p_i$, while the Gaussian geometry and appearance remain fixed. The resulting support is denoted by $\mathbf{s}_q$. Its rendered mask in view $v$ is
\begin{equation}
\widehat{M}_v(\mathbf{x}) =
\mathbb{I}\!\left[
\sum_{i=1}^{N}
w_{v,i}(\mathbf{x})s_{q,i}
\geq\tau_v
\right],
\label{eq:esr_rendering}
\end{equation}
where $\mathbf{x}$ denotes a pixel, $w_{v,i}(\mathbf{x})$ is the alpha-compositing contribution of Gaussian $i$, and $\tau_v$ is a rendering threshold calibrated from the accepted observation masks. Additional definitions are provided in the appendix.

\section{Experiments}
\label{sec:experiments}

\subsection{Experimental Setup}
\label{sec:experimental_setup}

\paragraph{Datasets.}
We evaluate language grounding on AeroRef3D, which consists of UrbanBIS-Ref (Qingdao, Lihu, and Wuhu) and GauU-Ref (Campus, SMBU, and SZIIT). The benchmark contains zero-, single-, and multi-target queries covering spatial--attribute, commonsense, functional, and hypothetical reasoning. For open-vocabulary segmentation, we evaluate on two benchmarks. We use four scenes from UrbanBIS~\citep{yang2023urbanbis}: Yingrenshi, Yuehai, Longhua-1, and Longhua-2. We also evaluate on 3D-AS~\citep{tang2025semantic}, covering City, Country, and Port environments. We provide details of AeroRef3D in the appendix.

\paragraph{Baselines and metrics.}
We compare two baseline groups. The first covers open-vocabulary GS segmentation~\citep{shi2024legaussians,wu2024opengaussian,
li2025instancegaussian,wang2025ag2aussian,zhu2025unifiedlift,zhu2025cos3d}: LEGaussians, OpenGaussian, InstanceGaussian, AG$^2$aussian~(AG$^2$S), Unified-Lift, and COS3D. The second includes language-guided GS grounding methods: ReasonGrounder, ReLaGS, and REALM~\citep{liu2025reasongrounder,xie2026relags,shi2026realm}. We evaluate these methods across both language grounding and open-vocabulary segmentation benchmarks. Following previous works~\citep{kerr2023lerf,qin2024langsplat,shi2024legaussians,lyu2024gaga}, we report mIoU and mBIoU to quantitatively evaluate the quality of 3D grounding and segmentation results.

\paragraph{Implementation details.}
We represent each scene using a standard 3DGS optimized for 30k iterations. We use Qwen3.5-35B-A3B~\citep{qwen3.5} as the reasoning model and SAM~3~\citep{carion2025sam3segmentconcepts} for mask prediction. For contribution-aware lifting, we set the foreground-ratio threshold to $\eta_r=0.55$ and the relative-mass threshold to $\eta_m=0.01$. For AQVE, the hard view budget is $B=24$, and up to $M=5$ hypotheses are used to evaluate view utility. We set the hypothesis-utility weight to $\lambda_{\mathrm{IG}}=0.50$ and the negative-evidence weight to $\lambda_-=0.25$. For ESR, we use $k=10$ spatial neighbors and set the graph pairwise-consistency weight to $\lambda_g=1.0$. All experiments are conducted on an NVIDIA L40 GPU. 

\subsection{Experimental Results}
\label{sec:experimental_results}
\begin{figure*}[t]
\centering
\includegraphics[width=0.97\textwidth]{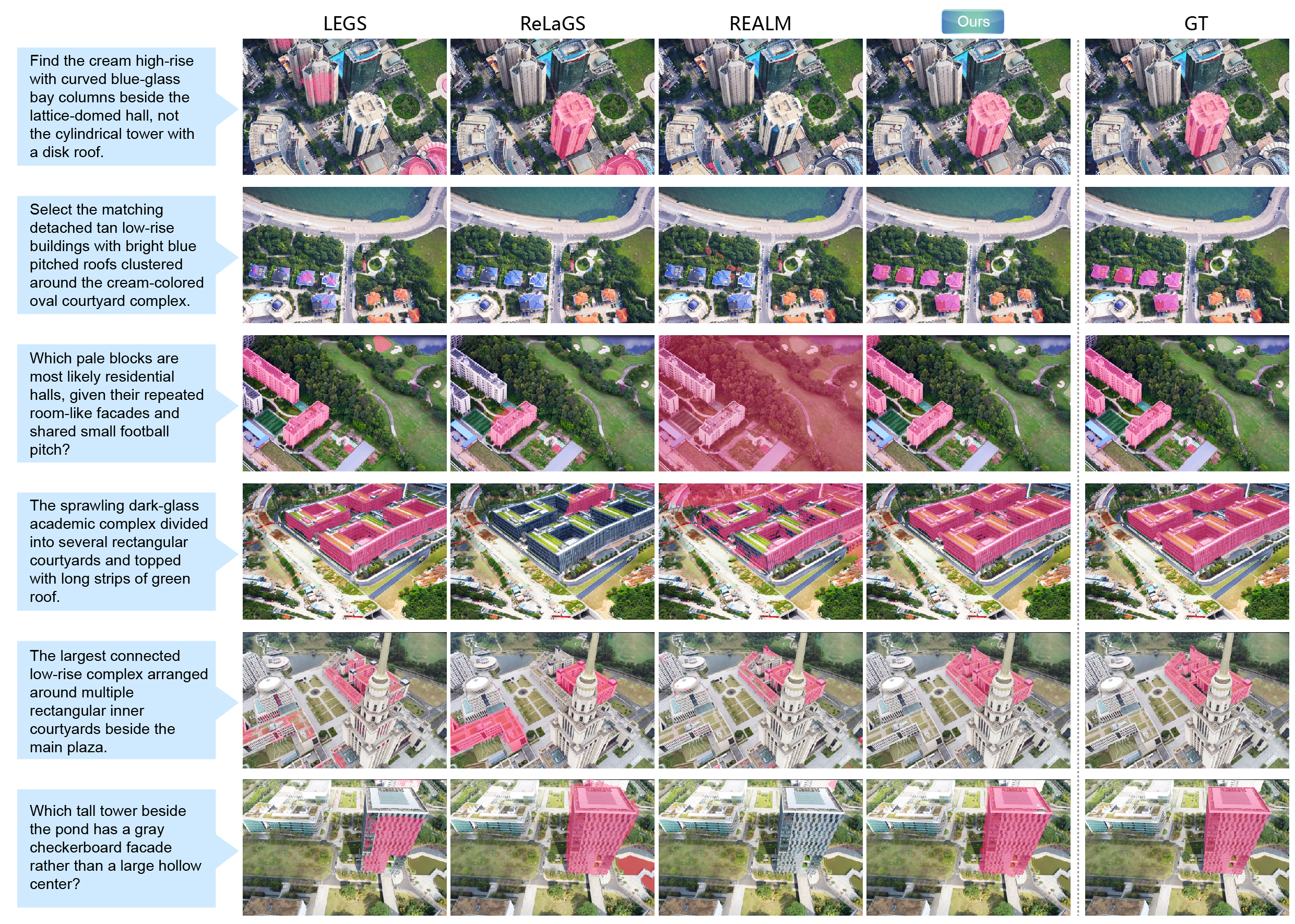}
\caption{
Qualitative comparison on AeroRef3D.
Pink overlays denote the predicted and ground-truth regions for the queries shown on the left.
AeroGround yields more complete and cleaner grounding results with less background leakage than the compared methods.
}
\label{fig:aeroref3d}
\end{figure*}

\begin{figure*}[t]
\centering
\includegraphics[width=0.97\textwidth]{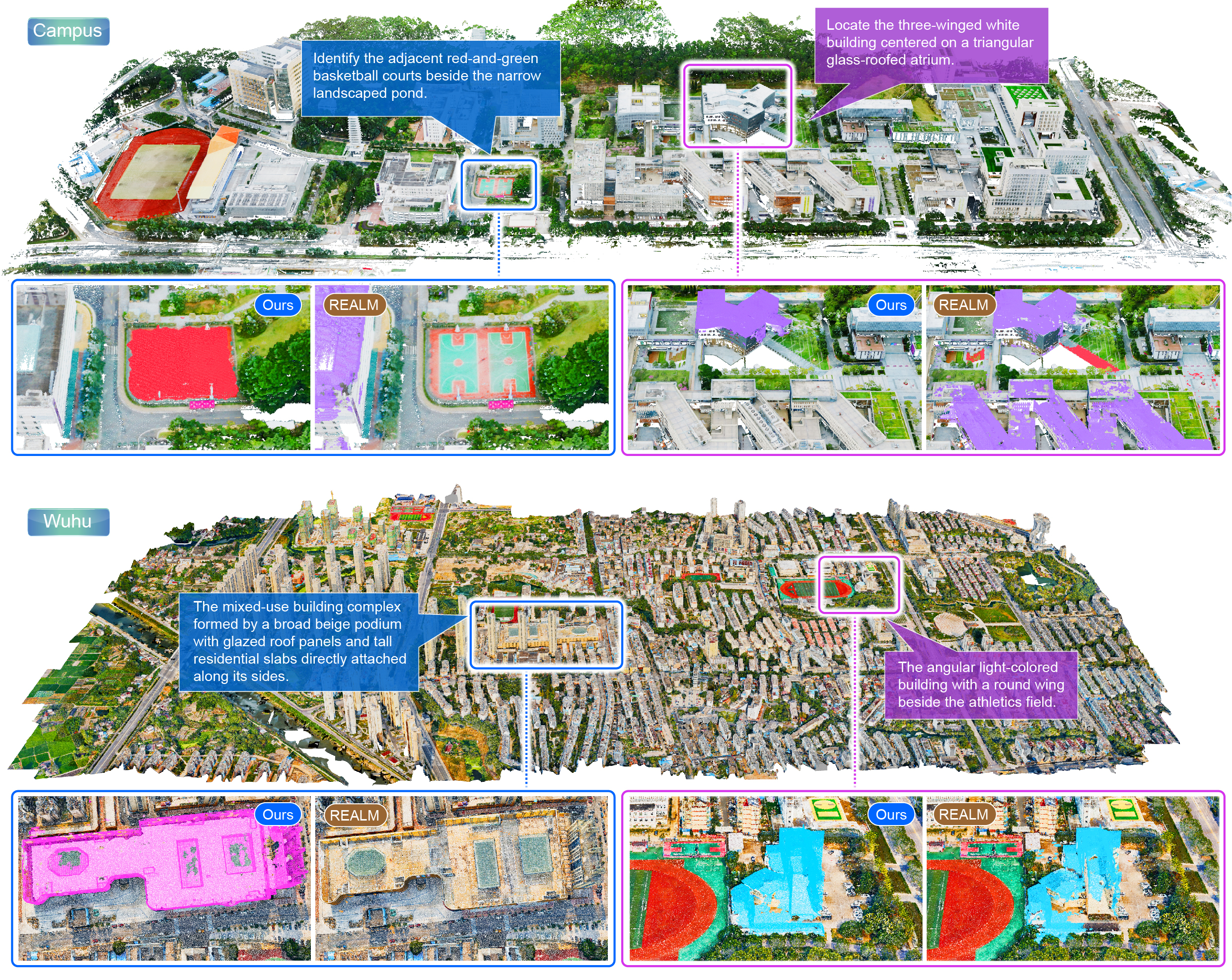}
\caption{
Qualitative comparison of language-guided 3D grounding on AeroRef3D.
Representative examples from Campus and Wuhu show more accurate target
localization and better spatial coverage of the target with reduced background
leakage compared with REALM.
}
\label{fig:aeroref3d_PC}
\end{figure*}

\paragraph{Language grounding.}
Table~\ref{tab:urbanbis_gauuscene} shows that AeroGround achieves the highest mIoU and mBIoU across all six AeroRef3D scenes. Open-vocabulary baselines struggle with attribute and relational constraints, while grounding and reasoning baselines still suffer from target confusion and incomplete support.
On the 275 annotations with nonempty ground-truth masks, AeroGround achieves 75.13 mIoU and 61.83 mBIoU, compared with 30.46 and 24.36 for the strongest baseline, REALM (Appendix~\ref{ag:grouped}).
As shown in Fig.~\ref{fig:aeroref3d}, AeroGround improves both target localization and spatial coverage. Following PointGS~\citep{Song_2026_CVPR}, we further transfer the Gaussian-level target support to the original scene point clouds and visualize the grounding results in Fig.~\ref{fig:aeroref3d_PC}.

\paragraph{Open-vocabulary segmentation.}
Table~\ref{tab:open_vocab_main} shows that AeroGround achieves the highest average mIoU on UrbanBIS (72.59) and 3D-AS (62.93), demonstrating that the framework generalizes beyond language grounding to category-level open-vocabulary segmentation. Qualitative comparisons on both benchmarks are provided in Appendix~\ref{sec:additional_experiments}.

\begin{table}[t]
\centering
\caption{
Quantitative comparison of language grounding on AeroRef3D. The top three results are highlighted with red, orange, and yellow backgrounds, respectively.
}
\label{tab:urbanbis_gauuscene}
\setlength{\tabcolsep}{3.75pt}
\renewcommand{\arraystretch}{1.00}

\resizebox{\textwidth}{!}{
\begin{tabular}{l|cc|cc|cc|cc|cc|cc}
\toprule

\multirow{3}{*}{Method}
& \multicolumn{6}{c|}{UrbanBIS-Ref}
& \multicolumn{6}{c}{GauU-Ref} \\

\cmidrule(lr){2-7}
\cmidrule(lr){8-13}

& \multicolumn{2}{c|}{Qingdao}
& \multicolumn{2}{c|}{Lihu}
& \multicolumn{2}{c|}{Wuhu}
& \multicolumn{2}{c|}{Campus}
& \multicolumn{2}{c|}{SMBU}
& \multicolumn{2}{c}{SZIIT} \\

\cmidrule(lr){2-3}
\cmidrule(lr){4-5}
\cmidrule(lr){6-7}
\cmidrule(lr){8-9}
\cmidrule(lr){10-11}
\cmidrule(lr){12-13}

& mIoU$\uparrow$ & mBIoU$\uparrow$
& mIoU$\uparrow$ & mBIoU$\uparrow$
& mIoU$\uparrow$ & mBIoU$\uparrow$
& mIoU$\uparrow$ & mBIoU$\uparrow$
& mIoU$\uparrow$ & mBIoU$\uparrow$
& mIoU$\uparrow$ & mBIoU$\uparrow$ \\

\midrule

LEGS
& 33.59
& \cellcolor{secondorange}32.44
& 23.91
& 20.69
& \cellcolor{secondorange}32.15
& \cellcolor{secondorange}25.06
& 38.42
& \cellcolor{thirdyellow}32.95
& 25.05
& 22.70
& 34.03
& \cellcolor{thirdyellow}25.55 \\

OpenGS
& 24.49
& 23.09
& \cellcolor{thirdyellow}27.12
& \cellcolor{thirdyellow}22.01
& 12.97
& 11.98
& 27.61
& 26.54
& 19.23
& 17.57
& 19.63
& 18.02 \\

InsGS
& 10.99
& 9.61
& 10.05
& 6.36
& 17.14
& 11.71
& 9.11
& 4.86
& 10.97
& 5.75
& 6.50
& 4.83 \\

AG$^{2}$S
& \cellcolor{secondorange}37.41
& 29.14
& 20.71
& 16.85
& 20.10
& 17.55
& 28.47
& 18.13
& 23.33
& 16.82
& 29.37
& 22.81 \\

Unified-Lift
& \cellcolor{thirdyellow}37.23
& \cellcolor{thirdyellow}31.54
& \cellcolor{secondorange}35.68
& \cellcolor{secondorange}28.52
& 20.26
& 17.54
& \cellcolor{thirdyellow}39.81
& 29.95
& 21.63
& 16.74
& \cellcolor{thirdyellow}34.82
& 25.44 \\

COS3D
& 31.62
& 17.66
& 22.79
& 17.74
& \cellcolor{thirdyellow}29.85
& \cellcolor{thirdyellow}19.74
& 23.49
& 15.09
& 19.44
& 14.04
& 24.77
& 12.92 \\

\midrule

ReasonGrounder
& 22.97
& 15.68
& 12.56
& 8.98
& 14.94
& 10.52
& 24.14
& 16.27
& 28.28
& 21.98
& 29.80
& 20.04 \\

ReLaGS
& 32.11
& 27.43
& 14.05
& 10.94
& 19.84
& 16.18
& 34.45
& 25.87
& \cellcolor{thirdyellow}41.30
& \cellcolor{thirdyellow}33.84
& \cellcolor{secondorange}35.03
& \cellcolor{secondorange}26.22 \\

REALM
& 34.04
& 28.73
& 10.75
& 6.98
& 19.93
& 16.13
& \cellcolor{secondorange}40.59
& \cellcolor{secondorange}35.34
& \cellcolor{secondorange}54.85
& \cellcolor{secondorange}46.22
& 19.35
& 15.75 \\

Ours
& \cellcolor{bestred}81.53
& \cellcolor{bestred}69.63
& \cellcolor{bestred}78.17
& \cellcolor{bestred}68.19
& \cellcolor{bestred}75.79
& \cellcolor{bestred}66.85
& \cellcolor{bestred}86.04
& \cellcolor{bestred}74.49
& \cellcolor{bestred}71.54
& \cellcolor{bestred}62.70
& \cellcolor{bestred}85.10
& \cellcolor{bestred}72.08 \\

\bottomrule
\end{tabular}
}

\end{table}

\begin{table}[t]
\centering
\caption{
Open-vocabulary segmentation results on UrbanBIS and 3D-AS.
We report mIoU. The top three results are highlighted with red, orange, and yellow backgrounds, respectively.
}
\label{tab:open_vocab_main}

\resizebox{\textwidth}{!}{
\begin{tabular}{l|ccccc|cccc}
\toprule
\multirow{2}{*}{Method}
& \multicolumn{5}{c|}{UrbanBIS}
& \multicolumn{4}{c}{3D-AS} \\

\cmidrule(lr){2-6}
\cmidrule(lr){7-10}

& Yingrenshi
& Yuehai
& Longhua-1
& Longhua-2
& Avg.
& City
& Country
& Port
& Avg. \\

\midrule

LEGS
& 33.18 & 26.37 & 26.39 & 26.67 & 28.15
& 16.39 & 13.85 & 11.02 & 13.75 \\

OpenGS
& 32.69
& \cellcolor{secondorange}42.78
& \cellcolor{thirdyellow}38.45
& \cellcolor{thirdyellow}33.65
& \cellcolor{secondorange}36.89
& 15.31 & 13.32 & 18.32 & 15.65 \\

InsGS
& 28.88 & 30.61 & 30.91 & 28.25 & 29.66
& 12.81 & 13.90 & 14.65 & 13.79 \\

AG$^2$S
& \cellcolor{thirdyellow}33.33
& 20.68
& \cellcolor{secondorange}43.34
& \cellcolor{secondorange}39.64
& \cellcolor{thirdyellow}34.25
& 21.17
& \cellcolor{thirdyellow}22.79
& 14.00
& 19.32 \\

Unified-Lift
& \cellcolor{secondorange}33.41
& \cellcolor{thirdyellow}32.44
& 31.06
& 30.80
& 31.93
& \cellcolor{thirdyellow}30.06
& 19.91
& \cellcolor{secondorange}47.80
& \cellcolor{thirdyellow}32.59 \\

COS3D
& 10.53 & 21.04 & 18.86 & 15.80 & 16.56
& 18.40 & 17.85 & 15.01 & 17.09 \\

\midrule

ReasonGrounder
& 20.52 & 12.97 & 29.87 & 22.48 & 21.46
& 19.42 & 14.33 & 19.19 & 17.65 \\

ReLaGS
& 9.90 & 10.81 & 20.13 & 11.74 & 13.15
& 20.80 & 17.10 & 28.10 & 22.00 \\

REALM
& 24.54 & 25.62 & 27.38 & 24.29 & 25.46
& \cellcolor{secondorange}48.28
& \cellcolor{secondorange}39.75
& \cellcolor{thirdyellow}46.70
& \cellcolor{secondorange}44.91 \\

Ours
& \cellcolor{bestred}75.67
& \cellcolor{bestred}69.01
& \cellcolor{bestred}72.23
& \cellcolor{bestred}73.44
& \cellcolor{bestred}72.59
& \cellcolor{bestred}67.90
& \cellcolor{bestred}55.14
& \cellcolor{bestred}65.75
& \cellcolor{bestred}62.93 \\

\bottomrule
\end{tabular}
}
\end{table}

\begin{table*}[t]
\centering
\small
\setlength{\tabcolsep}{3pt}
\renewcommand{\arraystretch}{1.12}
\captionsetup[subtable]{
  font=small,
  skip=3pt,
  justification=raggedright,
  singlelinecheck=false
}
\caption{
Ablations on UrbanBIS-Ref.
(a) Cumulative gains from AQVE and ESR at matched per-query view counts. Fixed retrieval uses direct-query SAM~3 here and MLLM-assisted localization in Table~\ref{tab:ag_matched_backbone}.
(b) AQVE observation analysis with 12 views per query. Grounding variants share the retrieved views. Retrieval variants share the MLLM-grounded SAM~3 pipeline.
}
\label{tab:ablations_combined}

\begin{subtable}[t]{0.49\textwidth}
\vspace{0pt}
\centering
\caption{Component contributions}
\label{tab:ablation_components}
\label{tab:ablation_aqve}
\label{tab:spatial_refinement}
\begin{tabular*}{\linewidth}{
  @{\extracolsep{\fill}}lrr@{}}
\toprule
\textbf{Variant}
& \textbf{mIoU}
& \textbf{mBIoU} \\
\midrule
Fixed retrieval + mask lifting
& 32.80 & 30.48 \\
+ Query-conditioned acquisition
& 64.90 & 53.66 \\
+ Hypothesis maintenance
& 71.58 & 59.83 \\
Full AQVE
& \textbf{74.47} & \textbf{62.56} \\
\midrule
+ Gaussian posterior fusion
& 76.76 & 66.88 \\
+ Unary/component refinement & 77.89 & 67.53 \\
+ Local geometric evidence & 78.24 & 67.95 \\
Full AeroGround 
& \textbf{78.49} & \textbf{68.22} \\
\bottomrule
\end{tabular*}
\end{subtable}\hfill
\begin{subtable}[t]{0.49\textwidth}
\vspace{0pt}
\centering
\caption{AQVE observation analysis}
\label{tab:aqve_observation}
\begin{tabular*}{\linewidth}{
  @{\extracolsep{\fill}}llrr@{}}
\toprule
\textbf{Factor}
& \textbf{Variant}
& \textbf{mIoU}
& \textbf{mBIoU} \\
\midrule
\multirow{3}{*}{Grounding}
& Raw query
& 29.73 & 28.07 \\
& Query planning
& 47.10 & 41.34 \\
& MLLM grounding
& \textbf{65.82} & \textbf{56.81} \\
\midrule
\multirow{3}{*}{Retrieval}
& View clustering
& 40.97 & 36.19 \\
& Raw-query CLIP
& 65.51 & 56.65 \\
& Multi-cue retrieval
& \textbf{68.40} & \textbf{58.47} \\
\bottomrule
\end{tabular*}
\end{subtable}
\end{table*}

\subsection{Ablation Studies}
\label{sec:ablations}
\paragraph{Component contributions.}
Table~\ref{tab:ablation_components} reports cumulative ablations on UrbanBIS-Ref.
For a fair comparison, retrieval-based controls use matched per-query view counts.

Starting from fixed retrieval and mask lifting, query-conditioned acquisition
provides the largest gain by selecting observations according to the query,
while hypothesis maintenance and hypothesis-guided exploration further improve
the grounding quality through cross-view association and \mbox{active evidence acquisition}.

\newpage
Starting from the full AQVE output, Gaussian posterior fusion improves the
initial 3D support, and geometric graph refinement further recovers missing
regions while suppressing unsupported foreground.
Together, these components yield the final AeroGround result of 78.49 mIoU
and 68.22~mBIoU, confirming the complementary contributions of AQVE and ESR.
Pairwise graph regularization adds 0.25 mIoU and 0.27 mBIoU beyond local geometric evidence. Appendix~\ref{ag:special} evaluates the two special-case rules separately.
\paragraph{AQVE observation analysis.}
Table~\ref{tab:aqve_observation} separately evaluates per-view grounding and
initial view retrieval using 12 views per query, before hypothesis filtering
and ESR. For the grounding ablation, we fix the same multi-cue-retrieved views and
compare raw-query prompting, planned-text prompting, and image-conditioned
MLLM grounding followed by SAM~3. All grounding variants use the same SAM~3 score threshold of $0.5$.

\newpage
For the retrieval ablation, we instead fix the downstream MLLM-grounded
SAM~3 pipeline and compare view clustering selection, raw-query CLIP retrieval,
and planned multi-cue retrieval, with the SAM~3 score threshold fixed to zero
for all retrieval variants. MLLM-grounded segmentation substantially outperforms the text-only variants,
highlighting the benefit of image-conditioned target verification and
localization. Multi-cue retrieval further improves over both view clustering selection and
raw-query CLIP retrieval, supporting the use of structured query cues for
view selection.

\begin{table}[!htbp]
\centering
\caption{Controlled comparisons on UrbanBIS-Ref. (a) All variants share the query planner, Qwen3.5-35B-A3B, SAM~3, and 3DGS geometry. (b) All variants use identical query-conditioned views and masks. We vary only cross-view association and refinement.}
\label{tab:ag_controlled}
\captionsetup[subtable]{font=small,skip=3pt,justification=raggedright,singlelinecheck=false}
\footnotesize
\setlength{\tabcolsep}{1pt}
\renewcommand{\arraystretch}{1.23}
\begin{subtable}[t]{0.49\linewidth}
\centering
\caption{Matched backbone}
\label{tab:ag_matched_backbone}
\begin{tabular*}{\linewidth}{@{\extracolsep{\fill}}lrr@{}}
\toprule
\textbf{Variant} & \textbf{mIoU} & \textbf{mBIoU} \\
\midrule
Fixed retrieval + MLLM + mask lifting & 70.51 & 59.69 \\
Fixed retrieval + MLLM + ESR & 73.84 & 61.82 \\
Full AQVE & 74.47 & 62.56 \\
Full AeroGround & \textbf{78.49} & \textbf{68.22} \\
\bottomrule
\end{tabular*}
\end{subtable}\hfill%
\begin{subtable}[t]{0.49\linewidth}
\centering
\caption{Matched observations}
\label{tab:ag_matched_obs}
\begin{tabular*}{\linewidth}{@{\extracolsep{\fill}}lrr@{}}
\toprule
\textbf{Association + refinement} & \textbf{mIoU} & \textbf{mBIoU} \\
\midrule
MaskClustering + mask lifting & 68.06 & 56.79 \\
MaskClustering + ESR & 70.84 & 59.22 \\
Hypothesis maintenance + mask lifting & 71.58 & 59.83 \\
Hypothesis maintenance + ESR & \textbf{74.49} & \textbf{62.79} \\
\bottomrule
\end{tabular*}
\end{subtable}
\end{table}

\paragraph{Controlled comparisons.}
Table~\ref{tab:ag_matched_backbone} isolates the contributions of AQVE and ESR by using the same MLLM-assisted localization and SAM~3 segmentation for fixed retrieval and AQVE.
Without ESR, AQVE improves mIoU and mBIoU by 3.96 and 2.87 points over fixed retrieval. ESR adds a further 4.02 and 5.66 points to AQVE.

To isolate cross-view association, we hold both the views and masks fixed in Table~\ref{tab:ag_matched_obs}.
With ESR, hypothesis maintenance improves mIoU and mBIoU by 3.65 and 3.57 points over \mbox{MaskClustering}~\citep{yan2024maskclustering}.

\paragraph{Active view selection and early stopping.}
On GauU-Ref, we compare AQVE and fixed ranking with the same hypothesis updates and early stopping rule (Appendix~\ref{ag:budget}, Table~\ref{tab:accuracy_cost}). At $B=24$, AQVE reduces the average number of views from 18.89 to 13.28 (29.7\%) and the number of Qwen calls from 19.89 to 14.28 (28.2\%).

\paragraph{Active disambiguation.}
We further evaluate view selection before ESR on 21 ambiguous instance annotations from SZIIT (Table~\ref{tab:ag_disambiguation}). We fix the candidate pools, view budget ($B=24$), and hypothesis updates across variants, and use the same stopping rule whenever early stopping is enabled.

\begin{table}[!htbp]
\centering
\normalsize
\setlength{\tabcolsep}{3pt}
\renewcommand{\arraystretch}{1.17}
\caption{Active view selection on the ambiguous SZIIT subset before ESR ($N=21$). Target accuracy is the percentage of annotations for which the correct target is selected.}
\label{tab:ag_disambiguation}
\begin{tabular*}{\linewidth}{@{\extracolsep{\fill}}lcrrr@{}}
\toprule
\textbf{View selection} & \textbf{Early stop} & \textbf{mIoU} & \textbf{mBIoU} & \textbf{Target acc. (\%)} \\
\midrule
Fixed ranking & No & 69.19 & 49.52 & 33.33 \\
Fixed ranking & Yes & 71.51 & 53.36 & 42.86 \\
\midrule
AQVE & No & 70.97 & 51.17 & 38.10 \\
AQVE & Yes & \textbf{76.17} & \textbf{54.48} & \textbf{66.67} \\
\bottomrule
\end{tabular*}
\end{table}

Without early stopping, AQVE improves mIoU and mBIoU over fixed ranking by 1.78 and 1.65 points. With early stopping, target selection accuracy increases from 42.86\% to 66.67\%.

\section{Conclusion}
\label{sec:conclusion}

We presented AeroGround, a query-time framework for language-guided 3D
grounding in large-scale aerial Gaussian scenes.
AeroGround addresses target disambiguation and 3D support refinement through
two complementary components.
AQVE maintains competing cross-view hypotheses and actively acquires
informative observations using visibility-aware evidence, while ESR
consolidates multi-view foreground and background evidence with local
geometric consistency to recover missing support and suppress foreground
leakage.
We also introduced AeroRef3D, a benchmark covering diverse reasoning types
and zero-to-many target queries across large-scale aerial scenes.
Experiments on AeroRef3D and two aerial open-vocabulary segmentation
benchmarks demonstrate consistent improvements over the evaluated baselines.

\clearpage
\subsection*{Acknowledgments}

This work was supported in part by Guangdong S\&T Program (2024B0101050004), NSFC (U26D9039, W2611096), ICFCRT (W2441020), Shenzhen Science and Technology Program (KJZD20240903100022028, KQTD20210811090044003), and Guangdong Provincial Key Laboratory of Visual Media and Multidimensional Intelligence (2026B1212010012).

\subsection*{AI use statement}

We used large language models to assist with drafting, revising, and polishing the manuscript. AeroGround uses Qwen3.5-35B-A3B for query planning and view-level target localization and verification. We additionally evaluated alternative Qwen and Gemini models in the model comparison experiments. For AeroRef3D construction, GPT-5.6 assisted in generating candidate queries, reasoning types, target descriptions, and target counts, all of which were subsequently reviewed and corrected by human annotators. The authors reviewed the AI-assisted manuscript content and take responsibility for the final paper, dataset, and reported results.

\section*{Ethics Statement}

This work presents AeroGround, a framework for language-guided 3D grounding in large-scale aerial Gaussian scenes. The research focuses on methodological advances in multi-view reasoning and 3D target localization. All experiments use publicly available aerial scene datasets and involve no personal identity information or sensitive personal attributes. The proposed benchmark focuses on scene-level objects, regions, and their spatial or functional relationships. The authors encourage responsible, legal, and privacy-preserving use of this technology, particularly in applications involving aerial imagery.

\bibliography{iclr2027_conference}
\bibliographystyle{iclr2027_conference}

\appendix
\clearpage

\begingroup
\raggedbottom
\setlength{\intextsep}{8pt plus 1pt minus 1pt}
\setlength{\textfloatsep}{10pt plus 2pt minus 2pt}
\hypersetup{hidelinks}
\begingroup
\setlength{\parskip}{0pt}
\noindent{\Large\scshape Appendix}\par\smallskip
\noindent{\bfseries Contents}\par\smallskip
\small\setlength{\baselineskip}{9.25pt}
\newcommand{\agEntry}[2]{%
  \noindent\hyperref[#2]{\textcolor[RGB]{39,87,130}{%
    \makebox[\linewidth][l]{\hspace*{#1}\makebox[2.7em][l]{\ref*{#2}}%
      \nameref*{#2}\hfill\pageref*{#2}}}}\par}
\agEntry{0pt}{sec:appendix_dataset}
\agEntry{0pt}{sec:supp_method}
\agEntry{1.5em}{sec:aqve_details}
\agEntry{1.5em}{sec:esr_details}
\agEntry{0pt}{sec:supp_implementation}
\agEntry{1.5em}{sec:supp_visual_models}
\agEntry{1.5em}{sec:supp_preprocessing}
\agEntry{1.5em}{sec:supp_prompt_design}
\agEntry{0pt}{ag:exp}
\agEntry{1.5em}{ag:budget}
\agEntry{1.5em}{ag:sensitivity}
\agEntry{1.5em}{ag:backbones}
\agEntry{1.5em}{ag:resources}
\agEntry{1.5em}{ag:runtime}
\agEntry{1.5em}{ag:grouped}
\agEntry{1.5em}{ag:special}
\agEntry{0pt}{sec:additional_experiments}
\agEntry{1.5em}{ag:components}
\agEntry{1.5em}{ag:failure}
\agEntry{0pt}{sec:scene_editing}
\endgroup
\medskip

\section{AeroRef3D Benchmark}
\label{sec:appendix_dataset}

\paragraph{Task definition and query types.}
AeroRef3D evaluates referring and reasoning segmentation in aerial 3D scenes. Given a natural-language query, the task is to identify the referred scene elements and recover their spatial extent. Queries cover four reasoning types: \emph{spatial--attribute} queries combine visible attributes with spatial relations; \emph{commonsense} queries require knowledge about objects and their surroundings; \emph{functional} queries identify targets through their uses or task requirements; and \emph{hypothetical} queries identify existing objects under imagined conditions. Hypothetical queries do not require generating new scene content. Reasoning type and scene-level target cardinality are annotated
separately: a query may refer to zero, one, or multiple objects.

\paragraph{Dataset composition.}
AeroRef3D is constructed on six large-scale aerial scenes from UrbanBIS and GauU-Scene, extending category-level segmentation to referring and reasoning segmentation with zero-, single-, and multi-target queries. Spatial--attribute and functional queries account for roughly half and one third
of the annotations, respectively, with the remaining queries covering commonsense
and hypothetical reasoning. UrbanBIS-Ref is constructed from the Qingdao, Lihu, and Wuhu scenes of UrbanBIS~\citep{yang2023urbanbis}. For Qingdao, we use a selected subregion of the original scene, referred to as Qingdao throughout the paper. GauU-Ref is constructed from the Lower Campus (abbreviated as Campus), SMBU, and SZIIT scenes of GauU-Scene~\citep{xiong2024gauu}. Each annotated pair consists of an evaluation image, a language query, and a binary target mask. For a multi-target query, each mask contains the visible regions of all referred objects in that image. Table~\ref{tab:benchmark_comparison} summarizes the task settings and query coverage of related aerial benchmarks. Zero-target queries refer to cases where no object in the scene satisfies the query; an empty mask in an individual view does not by itself indicate a zero-target query.

\begin{table*}[!htbp]
\centering
\caption{
Comparison of aerial 3D segmentation benchmarks under the evaluation settings used in this work.
AeroRef3D supports zero-, single-, and multi-target queries across four reasoning types. ``Words'' denotes category-name prompts, whereas ``Inst.'' denotes natural-language instructions.
UrbanBIS statistics refer to the four evaluated regions.
\textit{Open-Vocab.}: open-vocabulary segmentation;
\textit{Ref.}: explicit referring expressions;
\textit{S--A}: spatial--attribute;
\textit{Com.}: commonsense;
\textit{Func.}: functional;
\textit{Hyp.}: hypothetical reasoning.
}
\label{tab:benchmark_comparison}

\resizebox{\textwidth}{!}{
\begin{tabular}{l l l c c c c c c c c}
\toprule

\multirow{2}{*}{\textbf{Dataset}}
& \multirow{2}{*}{\textbf{Task}}
& \multirow{2}{*}{\shortstack{\textbf{Target}\\\textbf{Setup}}}
& \multirow{2}{*}{\textbf{Scenes}}
& \multirow{2}{*}{\shortstack{\textbf{Query}\\\textbf{Scale}}}
& \multirow{2}{*}{\shortstack{\textbf{Open-}\\\textbf{Vocab.}}}
& \multicolumn{5}{c}{\textbf{Referring and Reasoning}}  \\

\cmidrule(lr){7-11}

&
&
&
&
&
& \textbf{Ref.}
& \textbf{S--A}
& \textbf{Com.}
& \textbf{Func.}
& \textbf{Hyp.} \\

\midrule

3D-AS
& Semantic Seg.
& Category
& 9
& 630 Words
& $\checkmark$
& --
& --
& --
& --
& -- \\

UrbanBIS
& Semantic Seg.
& Category
& 4
& 176 Words
& $\checkmark$
& --
& --
& --
& --
& -- \\

\addlinespace[2pt]

\textbf{AeroRef3D (Ours)}
& \textbf{Reasoning Seg.}
& \textbf{Arbitrary}
& \textbf{6}
& \textbf{336 Inst.}
& $\checkmark$
& $\checkmark$
& $\checkmark$
& $\checkmark$
& $\checkmark$
& $\checkmark$ \\

\bottomrule
\end{tabular}
}

\end{table*}

\clearpage

\paragraph{Annotation and quality control.}
Figure~\ref{fig:dataset} illustrates the annotation pipeline.
We use GPT-5.6 Sol Ultra~\citep{openai2026gpt56} to jointly analyze multiple aerial views of the same scene and generate candidate annotations, including natural-language queries, reasoning types, target descriptions, and target counts.
The generated target descriptions are then used to prompt SAM~3~\citep{carion2025sam3segmentconcepts} for candidate masks.
All generated annotations are reviewed and corrected by a team of four human annotators, who verify query meaning, target identity and count, cross-view consistency, and mask boundaries.
Ambiguous queries and incorrect target descriptions are revised, while inaccurate masks are manually refined.
For hypothetical queries, human verification additionally ensures that the referred targets are existing scene objects consistent with the stated hypothetical condition.
Only human-verified queries and masks, with descriptions and mask boundaries corrected where necessary, are retained in the final benchmark.

\begin{figure*}[!htbp]
    \centering
    \includegraphics[width=\textwidth]{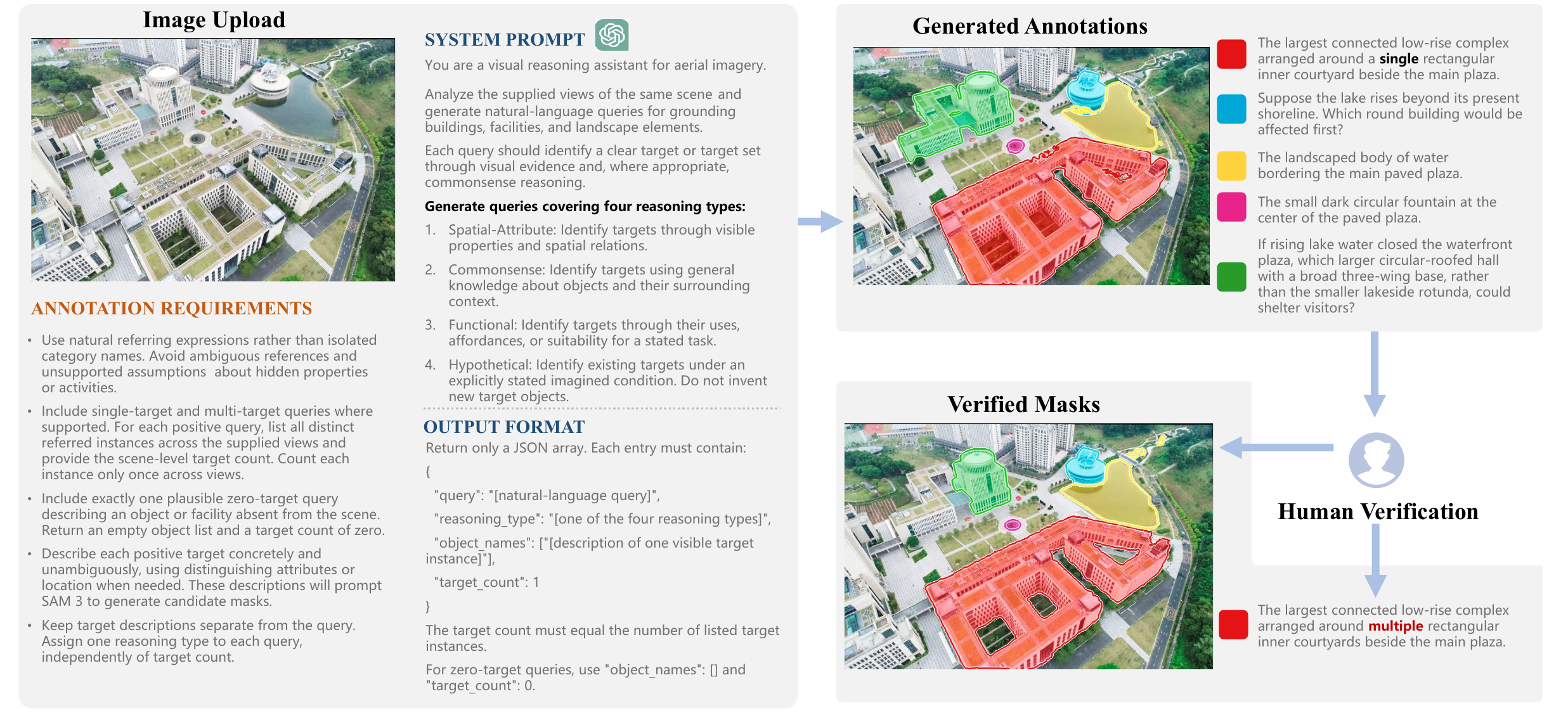}
    \caption{
Annotation pipeline of AeroRef3D.
GPT-5.6 Sol Ultra first generates candidate language annotations,
including queries, reasoning types, target descriptions, and target counts.
SAM~3 then generates candidate masks from the target descriptions.
Human annotators verify and correct queries, target identities, counts,
and mask boundaries to obtain the final annotations.
}
    \label{fig:dataset}
\end{figure*}

\paragraph{Evaluation protocol.}
All methods use the same training/test split, with test images reserved solely for evaluation. AeroGround constructs its grounding predictions from the training images and renders them at the test camera poses for comparison with the human-verified reference masks. For a predicted binary mask $P$ and its ground-truth mask $G$, we use
\begin{equation}
\operatorname{IoU}(P,G)=\frac{|P\cap G|}{|P\cup G|},
\qquad
\operatorname{BIoU}(P,G)=
\frac{|\mathcal{B}(P)\cap\mathcal{B}(G)|}
{|\mathcal{B}(P)\cup\mathcal{B}(G)|}.
\label{eq:supp_evaluation_metrics}
\end{equation}
Here, $\mathcal{B}(M)=M\setminus\operatorname{Erode}(M,d_b)$ denotes the inner boundary band. Following Boundary IoU~\citep{cheng2021boundary} and prior work~\citep{kerr2023lerf,qin2024langsplat,shi2024legaussians,lyu2024gaga}, we set $d_b=\max(1,\operatorname{round}(0.02\sqrt{H^2+W^2}))$, where $H$ and $W$ are the image dimensions. Erosion is applied for $d_b$ iterations using a $3\times3$ neighborhood with zero padding. Both scores are defined as one when both masks are empty, and zero when exactly one mask is empty. We average scores over annotated image--query pairs within each scene to obtain mIoU and mBIoU. Dataset-level results are unweighted averages of the constituent scene scores. Unless stated otherwise, evaluation includes both empty and nonempty ground-truth masks.

\clearpage

\section{Additional Method Details}
\label{sec:supp_method}
We follow the main-paper notation: $a$ indexes observation anchors, $h$ target hypotheses, $i$ Gaussians, and $c$ mutable graph components.

\subsection{AQVE}
\label{sec:aqve_details}

\paragraph{Association and evidence.}
Let $P_a^v$ be the binary rendering of anchor $a$ in view $v$, and $\mathcal{A}_h$ be the anchor set of hypothesis $h$.
We associate a new anchor with the best-matching hypothesis using
\begin{equation}
\kappa(a,b)=\sqrt{\operatorname{IoU}(P_a^{v_b},M_b)\operatorname{IoU}(P_b^{v_a},M_a)},
\qquad
\kappa(a,h)=\max_{b\in\mathcal{A}_h}\kappa(a,b).
\label{eq:supp_projection_agreement}
\end{equation}
Matches require $\kappa(a,h)\geq0.05$; connected hypotheses merge with one $(1,1)$ prior, and unmatched anchors initialize hypotheses.
A relation-supported fallback requires explicit query relations, at least two functional requirements, exactly two anchors from distinct single-anchor views, confidence $\geq0.9$, satisfied observable relations, and pairwise pose novelty $\geq0.35$.
An anchor of confidence $c_a$ contributes $c_a$, $c_a(1+\kappa(a,h))/2$, or $0.75c_a$ for initialization, geometric association, or fallback association, respectively.

For rendered support mass $L_a(v)$ over candidate pool $\mathcal{C}$, set $\nu_a(v)=L_a(v)/(\max_{u\in\mathcal{C}}L_a(u)+\epsilon)$ and $\nu_h(v)=1-\prod_{a\in\mathcal{A}_h}(1-\nu_a(v))$.
Only a no-target observation contributes negative evidence: $\Delta^-_{vh}=c_v^-\nu_h(v)\mathbb{I}[\nu_h(v)\geq0.60]$, where $c_v^-$ is absence confidence.
We apply the negative-evidence weight $\lambda_-=0.25$ once in Eq.~\ref{eq:hypothesis_update}. Supporting-view counts use distinct cameras.

\paragraph{View utility.}
Let $\widetilde r_v,\widetilde d_v$ be min--max normalized retrieval and contrastive scores over $\mathcal{C}$, assigning one to constant vectors.
The contrastive score is $d_v=\max(d_v^{\mathrm{target}},d_v^{\mathrm{alias}})+0.5d_v^{\mathrm{query}}-d_v^{\mathrm{confuser}}$, using the corresponding text--image similarities.
With observed views $\mathcal{O}_t$, camera centers $\mathbf{o}_v$, direction angles $\theta$ in degrees, and median positive nearest-camera distance $d_{\mathrm{scene}}$, define
\begin{equation}
\begin{aligned}
R(v)&=\widetilde r_v+0.5[\widetilde d_v-\widetilde r_v]_++5\times10^{-7}\widetilde d_v,\\
D_t(v)&=1-\exp\!\left[-\min_{u\in\mathcal{O}_t}\left(
\frac{\|\mathbf{o}_v-\mathbf{o}_u\|_2}{d_{\mathrm{scene}}}
+\frac{\theta(v,u)}{45}\right)\right],\\
S_t(v)&=1-\prod_{a\in\mathcal{A}_t}(1-\nu_a(v)),\\
U_{\mathrm{base}}(v)&=w_RR(v)+w_DD_t(v)+w_SS_t(v)-w_{\mathrm{red}}(1-D_t(v)).
\end{aligned}
\label{eq:supp_base_utility}
\end{equation}
Here $\mathcal{A}_t$ contains acquired anchors; initially $D_t=1$, and pairwise novelty uses one comparison view.
The weights $(w_R,w_D,w_S,w_{\mathrm{red}})$ are $(0.78,0.27,0,0.06)$ before the first anchor and $(3.12,0.22,0.72,0.12)$ thereafter.

Let $\mathcal{H}_M$ be the top-$M$ hypotheses ranked by $p_h$, breaking ties by supporting-view count and $P_h$.
For binary entropy $\mathsf{H}(p)=-p\log_2p-(1-p)\log_2(1-p)$, with $0\log_2 0=0$, and its mean $\overline H$ over $\mathcal{H}_M$,
\begin{equation}
U_{\mathrm{hyp}}(v)=
\frac{0.7}{|\mathcal{H}_M|}\sum_{h\in\mathcal{H}_M}\nu_h(v)\mathsf{H}(p_h)
+0.3\left(\max_h\nu_h(v)-\min_h\nu_h(v)\right)\overline H.
\label{eq:supp_hypothesis_utility}
\end{equation}
The extrema use $\mathcal{H}_M$.
We use up to $M=5$ hypotheses and a view budget of $B=24$, with $\lambda_{\mathrm{IG}}=0.5$ in Eq.~\ref{eq:view_selection}. Before any hypothesis exists, selection uses only $U_{\mathrm{base}}$.

\clearpage

\paragraph{Acceptance and stopping.}
With $n_h$ distinct supporting views, retain
\begin{equation}
\mathcal{H}_q=\{h:p_h\geq0.62\ \text{and}\ (n_h\geq2\ \text{or}\ J_h=1)\}.
\label{eq:supp_hypothesis_acceptance}
\end{equation}
$J_h=1$ requires exactly one anchor, confidence $\geq0.9$, satisfied relational checks when applicable, and mask-area fraction at least
$(0.00005,0.00050,0.00200,0.00800)$ for (tiny, small, medium, large) targets; mixed/unspecified scale uses $0.00050$.

For stopping, $\mathcal{S}_t$ lists currently eligible hypotheses in $\mathcal{H}_M$, retaining only the highest-ranked one for single-target scope.
Stability means a nonempty list unchanged across two consecutive iterations.
Let $H_b$ be its mean binary entropy and $H_c=-\sum_h\widehat p_h\log_2\widehat p_h/\log_2|\mathcal{S}_t|$, where $\widehat p_h=p_h/\sum_g p_g$ and $H_c=0$ for a singleton.
Use $H_{\mathrm{stop}}=(H_b+H_c)/2$ for single-target scope, and $H_b$ otherwise.
Stop at budget $B$ or pool exhaustion; early stopping additionally requires stability and either:
(i) at least three verified views with $H_{\mathrm{stop}}\leq0.3$; or
(ii) remaining utility below $0.16$, with single-target scope or no unresolved hypothesis in $\mathcal{H}_M$.
An unresolved hypothesis has $p_h\geq0.5$, $n_h<2$, and $J_h=0$; remaining utility uses the ranking that selected the current view.

\paragraph{Final hypothesis selection.}
A hypothesis groups one or more lifted observations. Different hypotheses can cover different parts of the same physical object. For single-target queries, the top-one restriction applies only to the stopping list $\mathcal{S}_t$. Entering this list does not by itself trigger termination.
At termination, AQVE applies Eq.~\ref{eq:supp_hypothesis_acceptance} to \emph{all} maintained hypotheses in $\mathcal{H}$. It fuses the accepted anchor supports by taking their pointwise maximum.

\medskip
\noindent\begin{minipage}{\linewidth}
\small
\renewcommand{\arraystretch}{1.13}
\begin{tabular}{@{}p{\linewidth}@{}}
\toprule
\textbf{AQVE hypothesis selection} \\
\midrule
$\operatorname{Accept}(h) \equiv (p_h \geq 0.62) \land (n_h \geq 2 \lor J_h = 1)$ \\
\textbf{loop} \\
\quad $\mathcal{H}_M \gets \operatorname{Top}_{M}(\mathcal{H})$ \\
\quad $\mathcal{S}_t \gets \{h \in \mathcal{H}_M \mid \operatorname{Accept}(h)\}$ \\
\quad \textbf{if} the query specifies a single target and $\mathcal{S}_t \neq \emptyset$ \textbf{then} $\mathcal{S}_t \gets \operatorname{Top}_{1}(\mathcal{S}_t)$ \\
\quad \textbf{if} the budget is exhausted, the pool is empty, or the early stopping rule holds \textbf{then break} \\
\quad Acquire the next view and update $\mathcal{H}$. \\
\textbf{end loop} \\
$\mathcal{H}_q \gets \{h \in \mathcal{H} \mid \operatorname{Accept}(h)\}$ \\
\textbf{return} $\operatorname{Fuse}(\mathcal{H}_q)$ if $\mathcal{H}_q \neq \emptyset$, otherwise $\mathbf{0}$ \\
\bottomrule
\end{tabular}
\end{minipage}

\paragraph{Single-target execution trace.}
Consider the SZIIT query \emph{``Locate the irregular landscaped pond that winds between the campus towers.''}
The saved observations and annotations show that $H_1$ covers the main water surface and $H_2$ covers a smaller part of the same pond beyond the footbridge.
Each tuple gives the posterior $p$, the number of supporting views $n$, and the single-view acceptance indicator $J$.

\medskip
\noindent\begin{minipage}{\linewidth}
\small
\setlength{\tabcolsep}{2pt}
\renewcommand{\arraystretch}{1.12}
\begin{tabular*}{\linewidth}{@{\extracolsep{\fill}}ccccc@{}}
\toprule
\textbf{Step} & $H_1$ $(p,n,J)$ & $H_2$ $(p,n,J)$ & \textbf{Stopping list} & \textbf{Final accepted set} \\
\midrule
1 & $(0.6610, 1, 1)$ & Not created & $H_1$ & --- \\
2 & $(0.7388, 2, 0)$ & $(0.6610, 1, 1)$ & $H_1$ & --- \\
6 & $(0.8637, 6, 0)$ & $(0.6610, 1, 1)$ & $H_1$ & $\{H_1,H_2\}$ \\
\bottomrule
\end{tabular*}
\end{minipage}
\medskip

\noindent At step~6, only $H_1$ appears in the stopping list. Both hypotheses satisfy Eq.~\ref{eq:supp_hypothesis_acceptance}, so AQVE fuses their complementary supports for the single annotated pond.

\clearpage

\subsection{ESR}
\label{sec:esr_details}

\paragraph{Observation evidence and fusion.}
$M_v$ unions accepted target masks in view $v$.
For hypothesis $h$, the representative $r_h$ maximizes union-mask area over its associated views.
Normally $\mathcal{V}_h=\mathcal{V}_q$; all-target queries with multiple hypotheses instead use each hypothesis's views and restrict its posterior to its lifted anchor-support union before taking the maximum over $h$.

Evidence covers initial support and its one-hop neighborhood, requiring opacity $\geq0.1$ for expanded nodes.
Let $t_{vi}=\sum_{\mathbf{x}}w_{v,i}(\mathbf{x})$; $f_{vi}$ and $b_{vi}$ are contribution fractions inside $M_v$ and the background outside $M_v$ and its two-pixel boundary band.
With $\sigma_v$ the median positive $t_{vi}$ in this domain,
\begin{equation}
\begin{aligned}
\gamma_{vi}&=1-\exp(-t_{vi}/\sigma_v),\\
e_{vi}^+&=\gamma_{vi}f_{vi},\qquad
e_{vi}^-=\gamma_{vi}b_{vi}\mathbb{I}[\gamma_{vi}\geq0.15]\mathbb{I}[b_{vi}\geq0.70].
\end{aligned}
\label{eq:supp_observation_evidence}
\end{equation}
Both values are zero for $t_{vi}\leq\epsilon$.
Representative views form separate unit-weight pose clusters.
Other views are greedily clustered within four median nearest-camera distances and $12$ degrees, using directions toward the initial-support median; minimize normalized spatial-plus-angular distance and update cluster centers after assignment.
For non-reference views, let $c_v=\sqrt{c_v^{\mathrm{seg}}c_v^{\mathrm{assoc}}}$, using maximum retained SAM~3 confidence and maximum positive anchor-to-mask cross-view IoU.
Fusion uses
\begin{equation}
\omega_v=\frac{c_v\max_{u\in\mathcal{P}(v)}c_u}{\max(\sum_{u\in\mathcal{P}(v)}c_u,\epsilon)},
\qquad
\rho_{vi}^{(t+1)}=\left[1+\left(\frac{o_{vi}-\bar p_i^{h,(t)}}{0.25}\right)^2\right]^{-1},
\label{eq:supp_fusion_weights}
\end{equation}
where $o_{vi}=e_{vi}^+/\max(e_{vi}^++e_{vi}^-,\epsilon)$.
Alternate two reweighting iterations with Eq.~\ref{eq:esr_posterior}, starting from unit weights; zero-evidence observations receive zero weight.
Unobserved initial-support nodes retain foreground support, while unobserved expanded nodes start at $0.5$.

Set $z_i=\sum_v\omega_ve_{vi}^+/\max(\sum_v\omega_v\gamma_{vi},\epsilon)$ and $u_i=\mathsf{H}(z_i)$, using $z_i=0.5$ when unobserved.
If at least two pose clusters observe $i$ and $u_i\geq0.9$, replace $\bar p_i^h$ in Eq.~\ref{eq:esr_anchor_commitment} by $\max(\bar p_i^h,0.5)$ for $\alpha_i>0.1$, or by $0.5$ otherwise.
Non-enclosed targets additionally retain $\max_{v\in\mathcal{V}_h}e_{vi}^+$ through a pointwise maximum.

\paragraph{Local graph and components.}
Within each pose cluster, normalized $\omega_v$ gives mean evidence $E_{\ell i}^{\pm}$.
A cluster observes $i$ when their sum exceeds $\epsilon$, and votes for a sign when its fraction is at least $0.6$.
Let $n_i^{\mathrm{vis}}$ count observing clusters and $q_i^\pm$ be their vote fractions.
The graph data probability $d_i$ uses robust fusion, admitting negative evidence only with at least $\max(2,\lceil0.25n_i^{\mathrm{vis}}\rceil)$ negative votes.
Reliability is $r_i^G=1-u_i$; outside the evidence domain, $(d_i,r_i^G)=(0.5,0)$.

Construct a four-hop $k$-nearest-neighbor graph around $\{i:p_i\geq0.5\}$, with $k=10$.
Let $\ell_i$ be the $k$th-neighbor distance, floored at the first percentile of positive distances.
We weight edges between mutual $k$-nearest neighbors by the spatial affinity $a_{ij}=\exp(-\|\boldsymbol{\mu}_i-\boldsymbol{\mu}_j\|_2^2/(2\ell_i\ell_j))$.
Fix foreground nodes satisfying $(p_i,d_i,r_i^G)\geq(0.5,0.9,0.5)$ and background nodes in the evidence domain with $p_i\leq0.2$, $u_i\leq0.5$.
Mutable nodes comprise unfixed foreground nodes, plus non-foreground nodes of opacity $\geq0.1$ outside the fixed-background set.
We group mutable nodes into connected components based on local affinities, treating isolated nodes as singletons.
Between components, $W_{cd}=\max_{(i,j)\in\mathcal{E}_{cd}}a_{ij}\log(1+|\mathcal{E}_{cd}|)$.
We use $\lambda_g=1$.

\clearpage

\paragraph{Component evidence.}
For $O_c=\{i\in c:n_i^{\mathrm{vis}}>0\}$, define
\begin{equation}
\begin{aligned}
Q_c^+&=|c|^{-1}\sum_{i\in c}r_i^Gd_i,&
Q_c^-&=|c|^{-1}\sum_{i\in c}r_i^G(1-d_i),\\
V_c^\pm&=\frac{\sum_{i\in O_c}q_i^\pm}{\max(|O_c|,1)},&
F_c&=|c|^{-1}|\{i\in c:p_i\geq0.5\}|.
\end{aligned}
\label{eq:supp_component_statistics}
\end{equation}
For each adjacent fixed node $j$, retain $b_{cj}=\max_{i\in c}a_{ij}$.
Let $n_c^\pm$ count foreground/background contacts, $\overline b_c^\pm$ be their mean weights, and $\mathbf{t}_{cj}$ be the unit direction from the component centroid toward $j$.
The foreground directional balance is $D_c^G=1-\|\sum_{j\in\mathcal{N}_c^+}b_{cj}\mathbf{t}_{cj}/\max(\sum_{j\in\mathcal{N}_c^+}b_{cj},\epsilon)\|_2$, or zero without foreground contacts.
Frontier nodes have a $k$-nearest neighbor outside the local graph; $n_c^\partial$ counts them, and $\overline b_c^\partial$ averages their maximum incident affinities.
Empty contact terms are zero.
Then
\begin{equation}
\begin{aligned}
T_c^+&=\overline b_c^+\log(1+n_c^+)(0.25+1.75D_c^G),\\
T_c^-&=\overline b_c^-\log(1+n_c^-),\qquad
T_c^\partial=\overline b_c^\partial\log(1+n_c^\partial),\\
A_c^+&=T_c^++0.25Q_c^++0.15F_c+0.50V_c^+,\\
A_c^-&=T_c^-+0.50T_c^\partial+0.25Q_c^-+0.50V_c^-.
\end{aligned}
\label{eq:supp_graph_unary}
\end{equation}

\paragraph{Support updates and rendering.}
Positive multi-view support requires $V_c^+\geq\max(0.30,V_c^-)$ and $|O_c|/|c|\geq0.20$.
Without this support and with fewer than three foreground contacts, set $A_c^+=0$.
Geometric enclosure requires at least three foreground contacts, $D_c^G\geq0.1$, planar coverage $\geq0.1$, and $n_c^\partial/|c|\leq0.1$.
Coverage is the middle-to-largest eigenvalue ratio of the contact-weighted second moment of $\mathbf{t}_{cj}$.

After graph cut, foreground-labeled additions require positive support or enclosure, at least half the nodes with opacity $\geq0.1$, and $A_c^+\geq A_c^-$.
Commit additions only if at least $40\%$ of observed mutable components are both eligible and positively supported; no observed components means no addition.
Background-labeled removals require $Q_c^-\geq Q_c^++0.05$ and $V_c^-\geq V_c^++0.05$.
Commit removals only when eligible foreground nodes collectively comprise at least $0.5\%$ of current foreground.
Committed additions/removals receive one/zero; other support values remain unchanged.

Calibrate absolute then relative rendering thresholds by mean IoU against accepted masks:
$\tau_v=\max(0.1,\min(\tau_{\mathrm{abs}},\tau_{\mathrm{rel}}\zeta_v))$,
where $\zeta_v$ averages up to 64 largest support values $\geq0.08$; fewer than 16 such pixels yields an empty mask.
Independently fused all-target components use their associated views for calibration.
Retain an addition-only graph proposal if agreement does not decrease, and a signed proposal if it improves agreement by at least $0.0025$.
Starting from $\mathbf{s}_q^0$, posterior and graph stages are accepted sequentially only with improvement $\geq0.0025$, retaining support and rendering parameters together.

\clearpage

\section{Implementation Details}
\label{sec:supp_implementation}

\subsection{Models}
\label{sec:supp_visual_models}

\paragraph{CLIP.}
We use pretrained CLIP ViT-L/14~\citep{radford2021learning} to encode multi-scale image regions and textual retrieval cues. Image features are computed once per scene. At query time, the planner's target descriptions, reference-landmark cues, and confuser descriptions are encoded and used to rank candidate views. The original query also contributes to retrieval according to the query-dependent retrieval policy. 
Each $W \times H$ image contributes 15 regions, including the full image, six $0.62W \times 0.78H$ crops on a $3 \times 2$ grid, and eight square crops of side $\min(0.50W,0.75H)$ on a $4 \times 2$ grid. We space crop origins evenly over valid positions without using queries or annotations.

Only training views enter retrieval and verification. We smooth the multi-cue CLIP scores along the image sequence and fit a two-component Gaussian mixture. We keep the ranked prefix through the last view whose posterior for the higher-mean component is at least $0.5$. We suppress views within four frames of a retained view in the same acquisition segment. We retain up to 30 candidates. AQVE verifies at most $B=24$ views.

\paragraph{SAM 3.}
We use the pretrained SAM~3 image model~\citep{carion2025sam3segmentconcepts}.
Both CLIP and SAM~3 remain frozen, without dataset-specific fine-tuning.
For each accepted localization, SAM~3 receives the source image,
a planner-produced target text prompt, and the MLLM-predicted boxes.
Box coordinates are converted from the normalized $[0,1000]$
coordinate system to image coordinates.
For multiple boxes, predicted masks are assigned to input boxes
using a greedy one-to-one matching based on box IoU.
We retain localizations with MLLM-reported confidence of at least
$0.9$ and require a box IoU of at least $0.10$ between the input
MLLM box and its matched SAM~3 box. Empty masks are discarded.
Each retained instance mask defines a separate anchor for the
contribution-aware lifting described in the main paper.
The direct-query SAM~3 baseline is an ablation setting and does
not use this MLLM-assisted localization procedure. For the observation ablations in
Table~\ref{tab:aqve_observation}, the grounding variants
share the default SAM~3 score threshold of $0.5$.
The retrieval variants retain the existing box-prompted
segmentation configuration, which uses MLLM verification
and box matching without an additional SAM~3 score
cutoff ($0.0$). Each configuration remains fixed within its respective
ablation.

\paragraph{MLLM.}
Unless otherwise specified, AeroGround and all evaluated MLLM-based 3D grounding and segmentation baselines use Qwen3.5-35B-A3B~\citep{qwen3.5} in non-thinking mode as the shared reasoning backbone. This setting controls for differences in the underlying MLLM when comparing methods.

\subsection{Preprocessing and Training}
\label{sec:supp_preprocessing}

\paragraph{Image resolution.}
We use image downsampling factors of $1$, $8$, and $6$ for 3D-AS, UrbanBIS, and GauU, respectively.
A factor of $1$ preserves the original image resolution, while factors of $8$ and $6$ reduce both image width and height by the corresponding factor.

\paragraph{Baseline preprocessing.}
For each baseline, we perform the method-specific mask generation
and feature extraction required by its implementation, including
SAM-based masks and CLIP or DINO~\citep{caron2021emerging} features
where applicable.
These preprocessing components remain method-specific and are
not replaced by AeroGround's CLIP and SAM~3 configuration.

\paragraph{Scene optimization.}
Gaussian-based baselines follow their respective optimization
procedures, with geometric reconstruction and semantic feature
learning performed either sequentially or jointly, depending
on the method.
AeroGround uses a standard 3DGS reconstruction and requires
no additional scene-specific semantic feature optimization.
Its query-specific Gaussian support is constructed at inference time.

\paragraph{Parameter selection.}
We selected a single global configuration for AQVE and ESR (Sec.~\ref{sec:experimental_setup}) by qualitatively inspecting training-view observations. Table~\ref{tab:hyperparameter_sensitivity} reports sensitivity on SZIIT.

\clearpage

\subsection{Prompt Design}
\label{sec:supp_prompt_design}

Figure~\ref{fig:prompt_design} shows the prompt templates used for
query planning and per-view verification in AQVE.
The two stages are deliberately separated: planning organizes the query
into structured retrieval and verification cues without accessing scene
images, whereas verification evaluates the resulting target criteria
against individual acquired observations.

\begin{figure*}[!htbp]
    \centering
    \includegraphics[width=.90\textwidth]{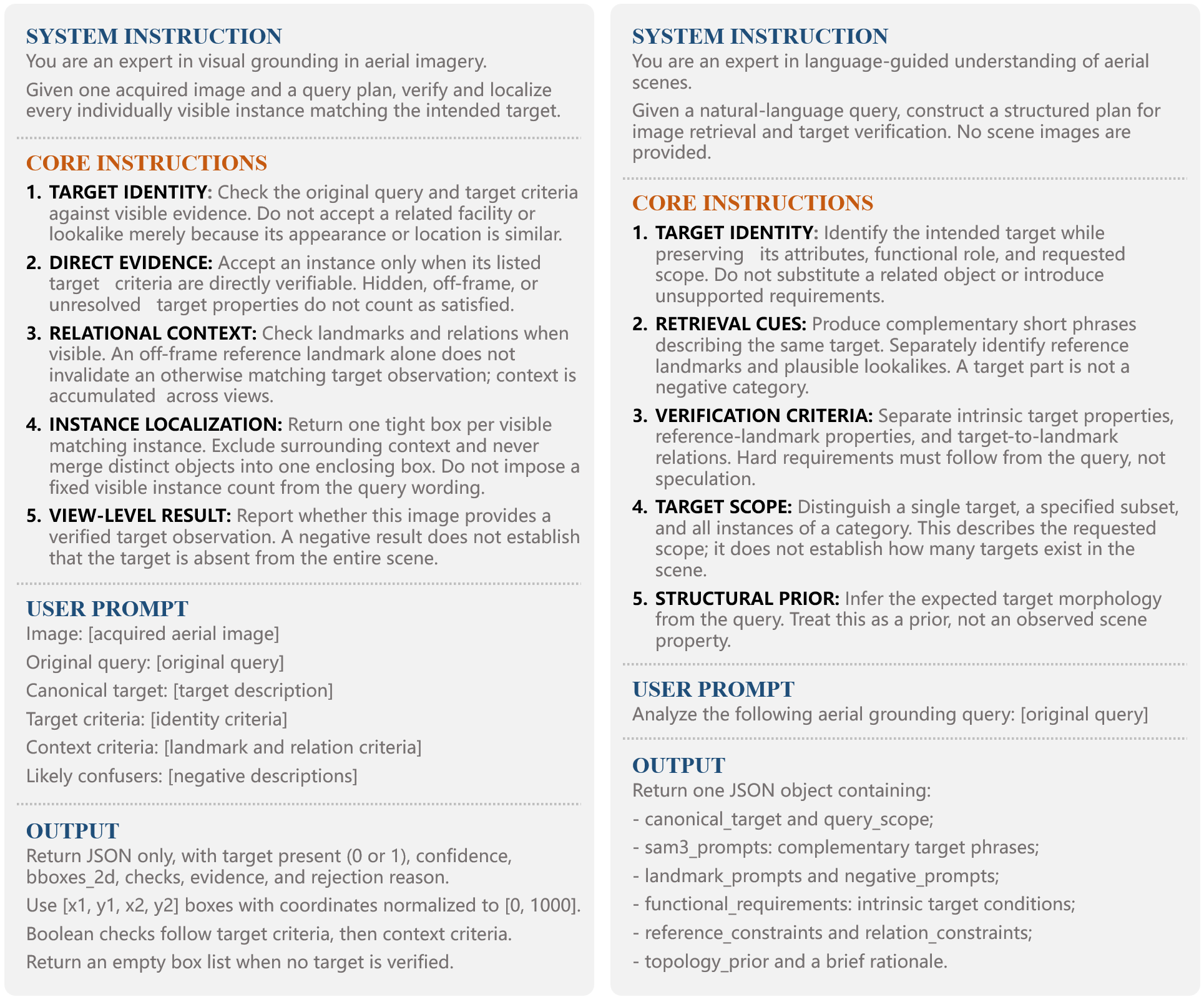}
    \caption{
    Prompt design of AeroGround.
    Right: the query-planning prompt decomposes the original query into
    structured retrieval cues, verification criteria, target scope, and
    structural priors.
    Left: the view-verification prompt evaluates these criteria against
    each acquired aerial image and returns instance-level localization
    and supporting evidence.
    }
    \label{fig:prompt_design}
\end{figure*}

\paragraph{Query planning.}
The planning prompt receives only the original query, without scene images.
It decomposes the query into a canonical target, retrieval cues, reference
landmarks, target attributes and relations, likely confusers, query scope,
and a coarse structural prior.
The prompt explicitly preserves the intended target semantics: related
objects or nearby facilities cannot substitute for the queried target,
and structural information is treated as a prior rather than an observed
scene property.
The resulting JSON representation provides complementary prompts for
retrieval and subsequent target verification, but does not establish
whether a matching target actually exists in the scene.

\paragraph{View verification.}
For each acquired view, the verification prompt receives the image together
with the original query and the structured criteria produced during query
planning.
It independently verifies every visible candidate against the target identity
criteria and, when observable, the associated relational context.
Target properties must be supported by direct visual evidence, while an
off-frame reference landmark does not by itself invalidate an otherwise
consistent observation.
Conversely, a relation that cannot be observed in the current image does not by itself provide evidence that the relation is satisfied.
The model returns a view-level presence judgment, confidence, instance-wise
bounding boxes, criterion-wise checks, and supporting or rejection evidence.
Each box is restricted to the visible extent of one matching instance, and
distinct objects are never merged into a single enclosing box.
Importantly, a negative result is interpreted only at the current-view level
and does not imply that the target is absent from the entire scene.

\clearpage

\setlength{\intextsep}{14pt plus 2pt minus 2pt}
\section{Additional Experiments and More Results}
\label{ag:exp}
In addition to the experiments reported in the main paper, we provide further analyses and results on hyperparameter robustness, MLLM compatibility, accuracy--cost trade-offs, runtime efficiency, generalization to additional aerial open-vocabulary benchmarks, and qualitative comparisons.

\subsection{Accuracy--Cost Trade-off}
\label{ag:budget}

Table~\ref{tab:accuracy_cost} compares AQVE with fixed view ranking under different exploration budgets.
Across all budgets, AQVE reduces the number of acquired views and MLLM calls while maintaining comparable grounding accuracy. The efficiency advantage becomes more pronounced as the available budget increases, indicating that AQVE can terminate once sufficient evidence has been collected instead of exhaustively consuming the view budget. At the default budget $B=24$, AQVE uses only 13.28 views and 14.28 Qwen calls on average, compared with 23.59 views and 24.59 calls for fixed ranking, corresponding to reductions of approximately 44\% and 42\%, respectively. These results demonstrate that AQVE effectively avoids redundant observations and provides a favorable accuracy--cost trade-off.

\begin{table*}[!htbp]
\centering
\normalsize
\setlength{\tabcolsep}{4pt}
\renewcommand{\arraystretch}{1.30}
\caption{
Accuracy--cost trade-off of AQVE on GauU-Ref. Results are averaged equally over Campus, SMBU, and SZIIT.
Fixed ranking follows a predetermined order without early stopping unless otherwise indicated. AQVE selects views adaptively and stops when sufficient evidence is obtained. Qwen calls include one query-planning call and one verification call per acquired view.
}
\label{tab:accuracy_cost}
\begin{tabular*}{\linewidth}{@{\extracolsep{\fill}}clrrrr@{}}
\toprule
\textbf{Budget $B$}
& \textbf{Policy}
& \textbf{Views}
& \textbf{Qwen Calls}
& \textbf{mIoU}
& \textbf{mBIoU} \\
\midrule
\multirow{2}{*}{6} & Fixed ranking & 6.00  & 7.00  & 73.42 & 63.74 \\
   & AQVE          & 5.86  & 6.86  & 73.18 & 63.41 \\
\midrule
\multirow{2}{*}{12} & Fixed ranking & 12.00 & 13.00 & 79.44 & 68.55 \\
   & AQVE          & 9.37  & 10.37 & 79.31 & 68.47 \\
\midrule
\multirow{2}{*}{18} & Fixed ranking & 17.93 & 18.93 & 80.36 & 69.51 \\
   & AQVE          & 11.74 & 12.74 & 80.21 & 69.44 \\
\midrule
\multirow{3}{*}{24} & Fixed ranking & 23.59 & 24.59 & 80.47 & 69.59 \\
   & Fixed ranking + early stop & 18.89 & 19.89 & 80.32 & 69.44 \\
   & AQVE (default)& 13.28 & 14.28 & 80.89 & 69.76 \\
\bottomrule
\end{tabular*}
\end{table*}

With the same hypothesis updates and early stopping rule at $B=24$, AQVE uses 29.7\% fewer views and 28.2\% fewer Qwen calls than fixed ranking, while improving mIoU and mBIoU by 0.57 and 0.32 points, respectively.

\clearpage

\subsection{Hyperparameter Sensitivity}
\label{ag:sensitivity}

Table~\ref{tab:hyperparameter_sensitivity} evaluates the sensitivity of
AQVE and ESR parameters on SZIIT.
For AQVE, performance is largely stable with respect to $M$, while increasing
the view budget $B$ beyond 24 provides negligible benefit.
$\lambda_{\mathrm{IG}}$ performs well over a moderate range but degrades under
extreme weighting, whereas introducing nonzero negative evidence through
$\lambda_{-}$ consistently improves performance.
For ESR, varying $k$ produces only minor changes, and $\lambda_g$ remains
virtually insensitive over the evaluated range.
Overall, the adopted defaults lie in stable high-performing regions and do
not require precise hyperparameter tuning.

\begin{table*}[!htbp]
\centering
\normalsize
\setlength{\tabcolsep}{4pt}
\renewcommand{\arraystretch}{1.28}
\captionsetup{width=1\textwidth}

\caption{
Stage-wise hyperparameter sensitivity on SZIIT.
AQVE parameters are evaluated before ESR, whereas ESR parameters are evaluated
after refinement with fixed AQVE outputs.
One parameter is varied at a time within each stage.
}
\label{tab:hyperparameter_sensitivity}

\begin{tabular*}{\linewidth}{
@{\extracolsep{\fill}}l c c l@{}
}
\toprule
\textbf{Stage}
& \textbf{Parameter}
& \textbf{Default}
& \textbf{Variations $\rightarrow$ mIoU} \\
\midrule

\multirow{4}{*}{AQVE}
& $B$
& 24
& 12 (80.28), 18 (80.38), \textbf{24 (83.35)}, 30 (83.33) \\

& $M$
& 5
& 1 (83.08), 3 (83.35), \textbf{5 (83.35)}, 7 (83.35) \\

& $\lambda_{\mathrm{IG}}$
& 0.50
& 0.25 (81.79), \textbf{0.50 (83.35)}, 0.75 (84.44), 1.00 (78.25) \\

& $\lambda_{-}$
& 0.25
& 0 (79.60), 0.125 (83.10), \textbf{0.25 (83.35)}, 0.50 (83.94) \\

\midrule

\multirow{2}{*}{ESR}
& $k$
& 10
& 5 (85.21), \textbf{10 (85.10)}, 20 (84.55) \\

& $\lambda_g$
& 1.00
& 0.50 (85.10), \textbf{1.00 (85.10)}, 2.00 (85.10) \\

\bottomrule
\end{tabular*}
\end{table*}

\subsection{Effect of MLLM Backbones}
\label{ag:backbones}

Table~\ref{tab:mllm_backbone} evaluates AeroGround with different open- and closed-source MLLMs on UrbanBIS-Ref. AeroGround performs consistently across all evaluated models, demonstrating broad compatibility with different MLLM backbones. Performance generally increases across the evaluated configurations, showing that AeroGround benefits from improved multimodal reasoning capabilities.

\begin{table}[!htbp]
\centering
\normalsize
\renewcommand{\arraystretch}{1.28}
\caption{AeroGround with different MLLM configurations on UrbanBIS-Ref.}
\label{tab:mllm_backbone}
\setlength{\tabcolsep}{4pt}
\begin{tabular*}{\linewidth}{@{\extracolsep{\fill}}lcrr@{}}
\toprule
\textbf{MLLM}
& \textbf{Open-Source}
& \textbf{mIoU}$\uparrow$
& \textbf{mBIoU}$\uparrow$ \\
\midrule
Qwen3.5-9B
& Yes
& 69.57
& 59.45 \\
Qwen3.5-27B
& Yes
& 74.30
& 65.37 \\
Qwen3.5-35B-A3B
& Yes
& 78.49
& 68.22 \\
Qwen3.5-Plus
& No
& 80.56
& 69.43 \\
Gemini-3.5-Flash-Lite
& No
& \textbf{83.16}
& \textbf{71.23} \\
\bottomrule
\end{tabular*}
\end{table}

\clearpage

\setlength{\intextsep}{8pt plus 1pt minus 1pt}
\subsection{Computational Efficiency}
\label{ag:resources}

Table~\ref{tab:resource_comparison} compares offline preparation, retained
storage, local query computation, and peak VRAM on SZIIT.
Offline measurements exclude separable RGB reconstruction, while local query
time excludes model loading and hosted MLLM inference.
AeroGround requires no scene-specific feature optimization, prepares its
retrieval cache in only 2.19 minutes, and retains only 0.08\,GiB of additional
scene data, substantially reducing preprocessing and storage costs.
This shifts more computation to query time, resulting in 7.47\,s of local
computation per query and a peak footprint of 11.60\,GiB.
The MLLM-dependent latency is analyzed separately in the runtime breakdown.

\begin{table*}[!htbp]
\centering
\small
\setlength{\tabcolsep}{4.5pt}
\renewcommand{\arraystretch}{1.0}

\caption{
Computational resource comparison on SZIIT. We report profiled offline scene costs, retained scene storage, and  query-time computation. Lower is better for all metrics.
}
\label{tab:resource_comparison}

\begin{tabular*}{\textwidth}{
@{\extracolsep{\fill}}lrrrrrr@{}
}
\toprule
\multirow{2}{*}{\textbf{Method}}
& \multicolumn{4}{c}{\textbf{Offline Scene Cost}}
& \multicolumn{2}{c}{\textbf{Query Cost}} \\
\cmidrule(lr){2-5}
\cmidrule(lr){6-7}
&
\shortstack{\textbf{Data Prep.}\\\textbf{(min)}}
&
\shortstack{\textbf{Optimization}\\\textbf{(min)}}
&
\shortstack{\textbf{Construction/}\\\textbf{Postproc. (min)}}
&
\shortstack{\textbf{Storage}\\\textbf{(GiB)}}
&
\shortstack{\textbf{Compute}\\\textbf{(s/query)}}
&
\shortstack{\textbf{Peak VRAM}\\\textbf{(GiB)}} \\
\midrule

LEGS
& 94.08
& $251.78^{\dagger}$
& --
& $1.92^{\S}$
& 0.139
& 9.25 \\

OpenGS
& 153.65
& 91.75
& 143.23
& $0.35^{\S}$
& 0.019
& 28.46 \\

InsGS
& 153.65
& $137.43^{\dagger}$
& $147.32^{\ddagger}$
& $0.24^{\S}$
& 0.019
& 24.93 \\

AG$^2$S
& 142.47
& $60.15^{\dagger}$
& 49.97
& $0.99^{\S}$
& 0.013
& 19.62 \\

Unified-Lift
& 58.57
& $178.40^{\dagger}$
& --
& $1.38^{\S}$
& 3.475
& 36.26 \\

COS3D
& 153.65
& 105.93
& 0.47
& $3.33^{\S}$
& 0.368
& 20.37 \\

\midrule

ReasonGrounder
& 154.65
& 21.39
& 0.04
& 11.60
& 9.734
& 19.62 \\

ReLaGS
& 503.39
& --
& 34.59
& 0.18
& 0.199
& 6.97 \\

REALM
& 58.57
& $167.01^{\dagger}$
& 0.16
& $1.43^{\S}$
& 15.013
& 31.38 \\

\midrule

\textbf{AeroGround}
& \textbf{2.19}
& --
& 0.08
& \textbf{0.08}
& 7.471
& 11.60 \\

\bottomrule
\end{tabular*}

\vspace{2pt}
\begin{minipage}{0.98\textwidth}
\footnotesize
$\dagger$: joint RGB--feature optimization with RGB cost retained.
$\ddagger$: additional 10k/5k optimization and language mapping.
$\S$: mixed RGB--feature files are retained in full.
``--'' denotes no separately timed stage.
\end{minipage}
\end{table*}

\subsection{Runtime Breakdown}
\label{ag:runtime}

Table~\ref{tab:module_runtime} reports module-wise
profiling on SZIIT.
The summed module time is 52.05\,s per query.
AQVE accounts for 49.56\,s, dominated by view grounding
at 42.76\,s, whereas ESR contributes 2.49\,s.
This indicates that view-level reasoning dominates
the measured computation, while posterior fusion
and geometric refinement add limited overhead.
AQVE acquires 12.60 views per query on average,
below the budget of $B=24$, and makes 13.60
Qwen3.5-35B-A3B calls, including query planning.

\begin{table}[!htbp]
\centering
\small
\setlength{\tabcolsep}{3pt}
\renewcommand{\arraystretch}{1.12}

\caption{
Module-wise runtime on SZIIT, averaged over all queries.
Modules are profiled with fixed inputs and loaded models.
Total time is the sum of module measurements.
}
\label{tab:module_runtime}

\begin{tabularx}{\linewidth}{@{}lXr@{}}
\toprule
\textbf{Stage} & \textbf{Module} & \textbf{s/query} \\
\midrule

\multirow{4}{*}{AQVE}
& Query planning and retrieval
& 6.14 \\

& View grounding
& 42.76 \\

& Hypothesis update and view selection
& 0.66 \\

& \textit{Subtotal}
& \textit{49.56} \\

\midrule

\multirow{3}{*}{ESR}
& Gaussian posterior fusion
& 1.51 \\

& Geometric graph refinement
& 0.98 \\

& \textit{Subtotal}
& \textit{2.49} \\

\midrule

\multicolumn{2}{@{}l}{\textbf{Total profiled time}}
& \textbf{52.05} \\

\midrule

\multicolumn{2}{@{}l}{Acquired views per query}
& 12.60 \\

\multicolumn{2}{@{}l}{Qwen3.5-35B-A3B calls per query}
& 13.60 \\

\bottomrule
\end{tabularx}
\end{table}

\clearpage

\setlength{\intextsep}{14pt plus 2pt minus 2pt}
\subsection{Grouped Evaluation on AeroRef3D}
\label{ag:grouped}

Table~\ref{tab:ag_grouped} groups the 336 AeroRef3D annotations by target cardinality and the 275 annotations with nonempty ground-truth masks by reasoning type. We follow the scene-wise averaging protocol in Appendix~\ref{sec:appendix_dataset}. On the nonempty subset, AeroGround achieves 75.13 mIoU and 61.83 mBIoU, exceeding REALM (30.46 mIoU and 24.36 mBIoU) by 44.67 and 37.47 points. The improvement therefore persists when empty ground-truth masks are excluded.

\begin{table}[!htbp]
\centering
\normalsize
\renewcommand{\arraystretch}{1.25}
\setlength{\tabcolsep}{3pt}
\caption{Grounding by target cardinality and reasoning type on AeroRef3D. $N$ counts evaluated annotations. For each group, we select the baseline with the highest mIoU and report its corresponding mBIoU.}
\label{tab:ag_grouped}
\begin{tabular*}{\linewidth}{@{\extracolsep{\fill}}lrlrrrr@{}}
\toprule
& & \multicolumn{3}{c}{\textbf{Best baseline}} & \multicolumn{2}{c}{\textbf{AeroGround}} \\
\cmidrule(lr){3-5}\cmidrule(l){6-7}
\textbf{Group} & $N$ & \textbf{Method} & \textbf{mIoU} & \textbf{mBIoU} & \textbf{mIoU} & \textbf{mBIoU} \\
\midrule
\multicolumn{7}{@{}l}{\textit{Target cardinality (all 336 annotations)}} \\
Zero-target & 61 & LEGS & 93.75 & 93.75 & \textbf{100.00} & \textbf{100.00} \\
Single-target & 217 & REALM & 32.29 & 25.50 & \textbf{74.83} & \textbf{60.61} \\
Multi-target & 58 & AG$^2$S & 35.95 & 27.68 & \textbf{77.54} & \textbf{66.90} \\
\midrule
\multicolumn{7}{@{}l}{\textit{Reasoning type (275 nonempty ground-truth masks)}} \\
Spatial--attribute & 175 & Unified-Lift & 31.35 & 25.37 & \textbf{74.54} & \textbf{61.00} \\
Commonsense & 19 & Unified-Lift & 47.55 & 37.38 & \textbf{75.00} & \textbf{62.16} \\
Functional & 50 & REALM & 46.03 & 35.76 & \textbf{78.50} & \textbf{63.70} \\
Hypothetical & 31 & ReLaGS & 36.91 & 31.92 & \textbf{70.17} & \textbf{58.30} \\
\bottomrule
\end{tabular*}
\end{table}

\subsection{Special-Case Rule Ablation}
\label{ag:special}

We remove the relation-supported fallback in AQVE and the retention rule for non-enclosed targets in ESR, individually and jointly (Table~\ref{tab:ag_special}). The two rules activate in 10.4\% and 11.9\% of cases, respectively. Removing both reduces mIoU by 0.34 points and mBIoU by 0.38 points on UrbanBIS-Ref.

\begin{table}[!htbp]
\centering
\normalsize
\renewcommand{\arraystretch}{1.25}
\setlength{\tabcolsep}{2pt}
\caption{Special-case rules on UrbanBIS-Ref. We report how often each rule is activated and the fraction of predictions that change when the rule is removed.}
\label{tab:ag_special}
\begin{tabular*}{\linewidth}{@{\extracolsep{\fill}}lrrrr@{}}
\toprule
\textbf{Variant} & \textbf{Activation} & \textbf{Changed outputs} & \textbf{mIoU} & \textbf{mBIoU} \\
\midrule
w/o relation-supported fallback & 10.4\% & 9.0\% & 78.41 & 68.10 \\
w/o non-enclosed target retention & 11.9\% & 11.9\% & 78.26 & 67.95 \\
w/o both rules & --- & --- & 78.15 & 67.84 \\
\midrule
Full AeroGround & --- & --- & \textbf{78.49} & \textbf{68.22} \\
\bottomrule
\end{tabular*}
\end{table}

\clearpage

\setlength{\intextsep}{17pt plus 2pt minus 2pt}
\section{Additional Qualitative Results}
\label{sec:additional_experiments}
We further provide additional qualitative comparisons in Figs.~\ref{fig:ground-seg-supp}--\ref{fig:PC-seg-supp}, \ref{fig:qualitative_urbanbis} and~\ref{fig:qualitative_3das}. These results complement the quantitative evaluation by illustrating the behavior of different methods across reasoning-based grounding and open-vocabulary semantic segmentation settings. AeroGround generally produces more complete target regions while reducing background leakage, particularly for small or visually ambiguous objects.

\subsection{Qualitative Component Ablation}
\label{ag:components}

Figure~\ref{fig:component_ablation_vis} qualitatively illustrates the
progressive effect of the main AeroGround components.
Starting from the AQVE output, Gaussian posterior fusion recovers additional
target support from multi-view evidence, improving mask completeness.
Geometric graph refinement further regularizes the recovered regions according
to local structure, leading to more complete and better-aligned target masks.

\begin{figure*}[!htbp]
    \centering
    \includegraphics[width=\textwidth]{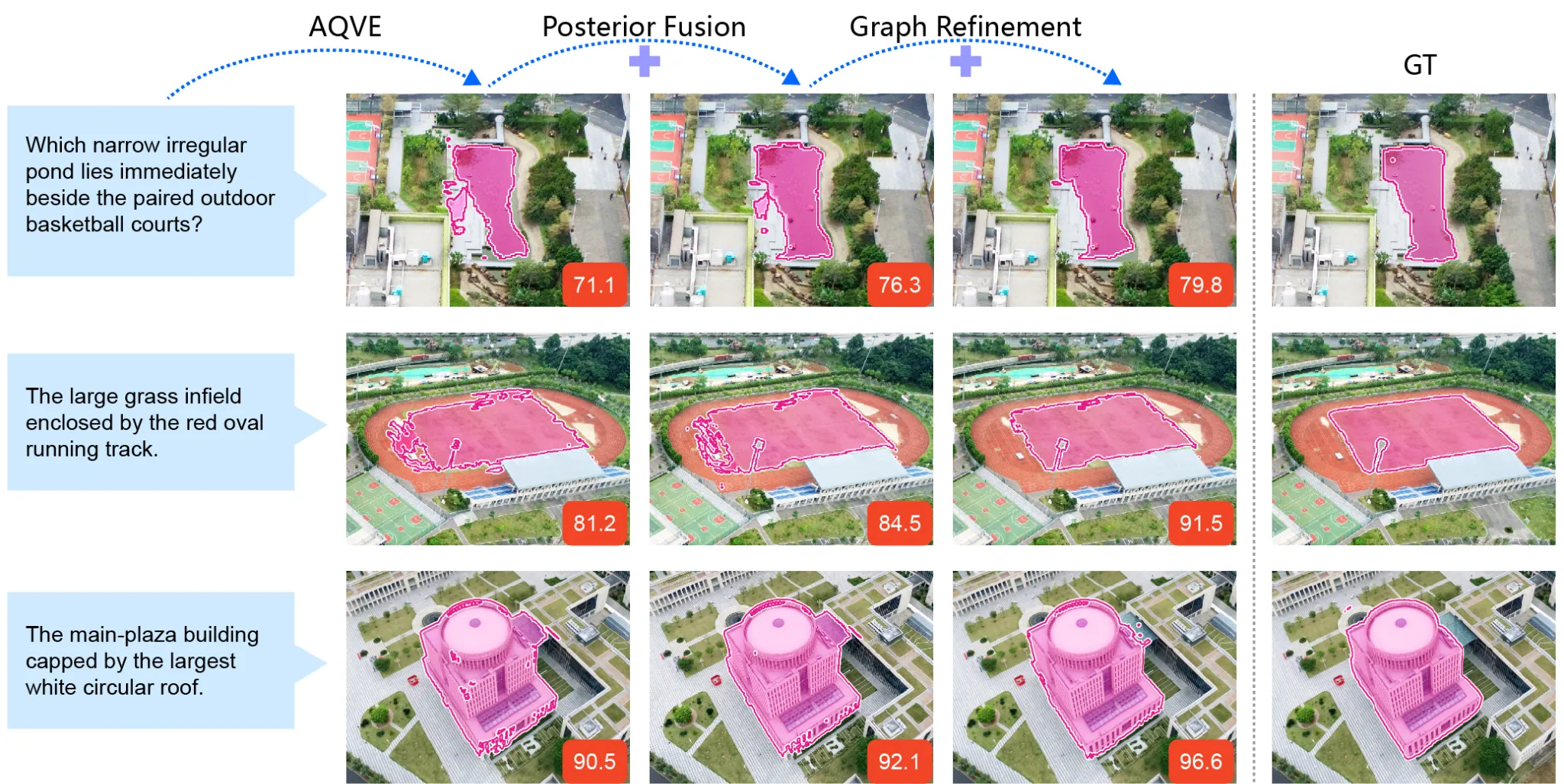}
    \caption{
    Qualitative component ablation of AeroGround.
    Starting from AQVE, Gaussian posterior fusion improves target mask coverage,
    while geometric graph refinement further regularizes the recovered structure.
    Numbers denote the per-example IoU.
    }
    \label{fig:component_ablation_vis}
\end{figure*}

\clearpage

\subsection{Failure Cases}
\label{ag:failure}

All 61 zero-target annotations yield empty predictions, with no false positives. Among the 275 annotations with nonempty ground-truth masks, 5 yield entirely empty predictions. Of the 58 multi-target annotations, 4 have at least one completely missed target, including one entirely empty prediction. We count a target as missed only if it is absent from the prediction. Partial boundary errors do not count as missed targets.

Figure~\ref{fig:failure_cases} shows representative failure cases of AeroGround.
In the first two examples, the correct targets are localized, but complex or
elongated structures remain partially incomplete, leading to under-segmented
3D support.
In the third example, the pedestrian bridge is correctly identified, but
foreground leakage appears on nearby road regions.
These failures mainly arise from incomplete support for complex structures and
boundary ambiguity around thin targets.

\begin{figure*}[!htbp]
    \centering
    \includegraphics[width=1\textwidth]{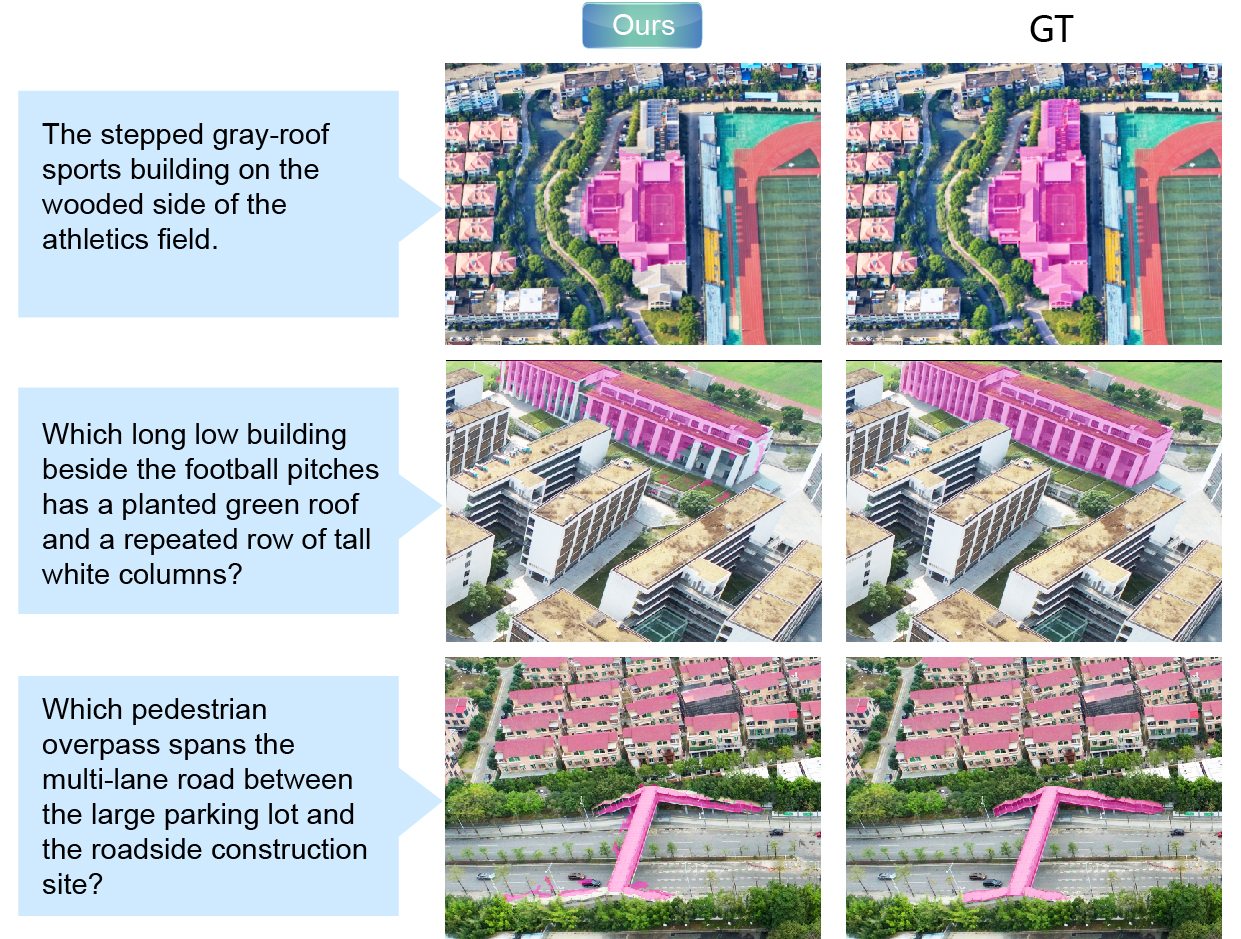}
    \caption{
Representative failure cases of AeroGround. The first two examples show incomplete extent recovery for complex or elongated structures, while the last example exhibits foreground leakage around a thin pedestrian bridge. Predictions are shown in pink alongside the corresponding ground truth.
}
\label{fig:failure_cases}
\end{figure*}

\clearpage

\begin{figure*}[p]
    \centering
    \includegraphics[width=\textwidth]{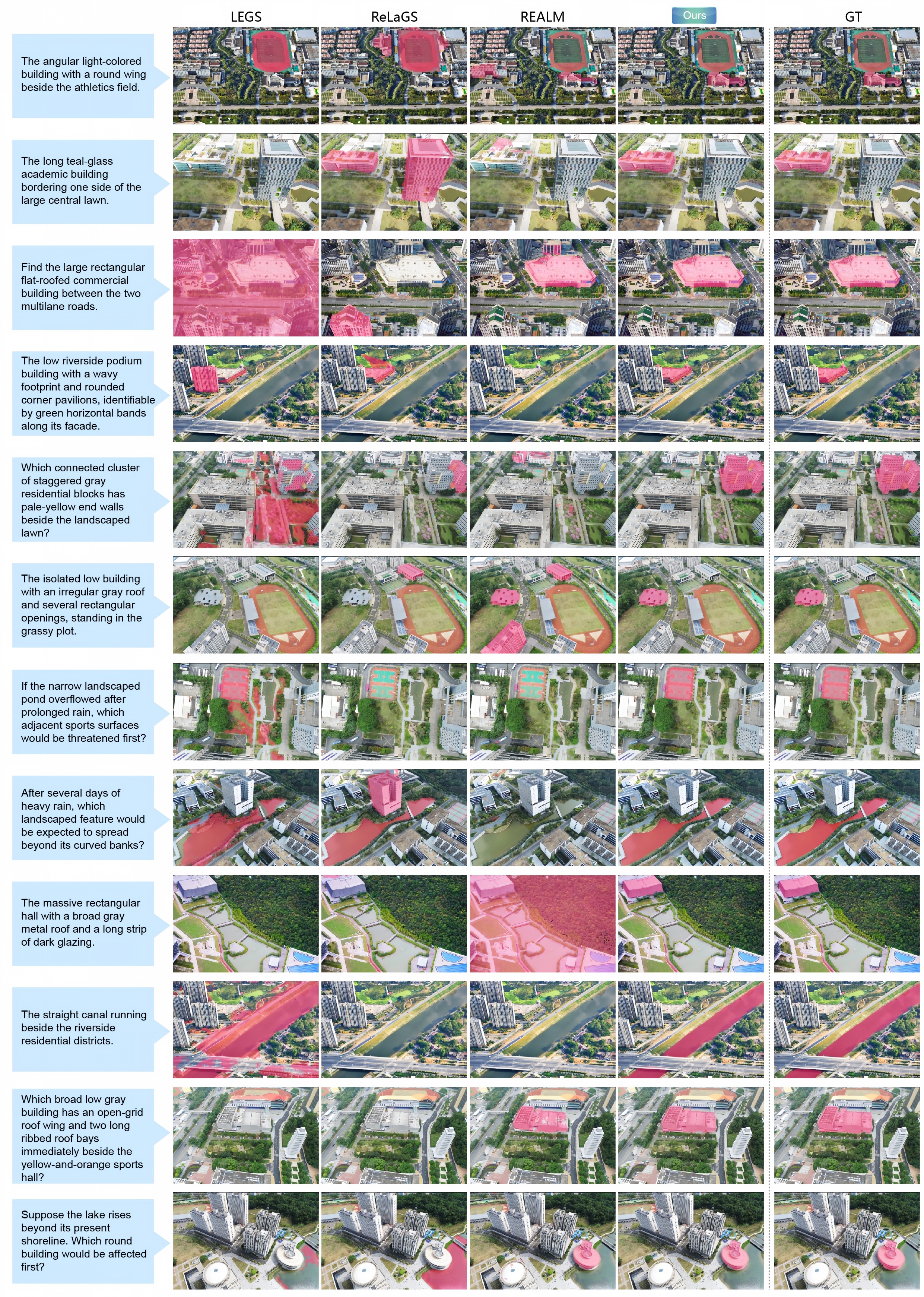}
    \caption{
   Additional qualitative comparisons of reasoning-based grounding on AeroRef3D.
    These examples complement the qualitative results in the main paper and
    cover a broader range of referring expressions and reasoning conditions.
    Compared with the baselines, AeroGround more consistently identifies the
    intended targets and produces cleaner, more complete grounding masks with
    reduced background leakage.
    }
    \label{fig:ground-seg-supp}
\end{figure*}

\begin{figure*}[p]
    \centering
    \includegraphics[width=\textwidth]{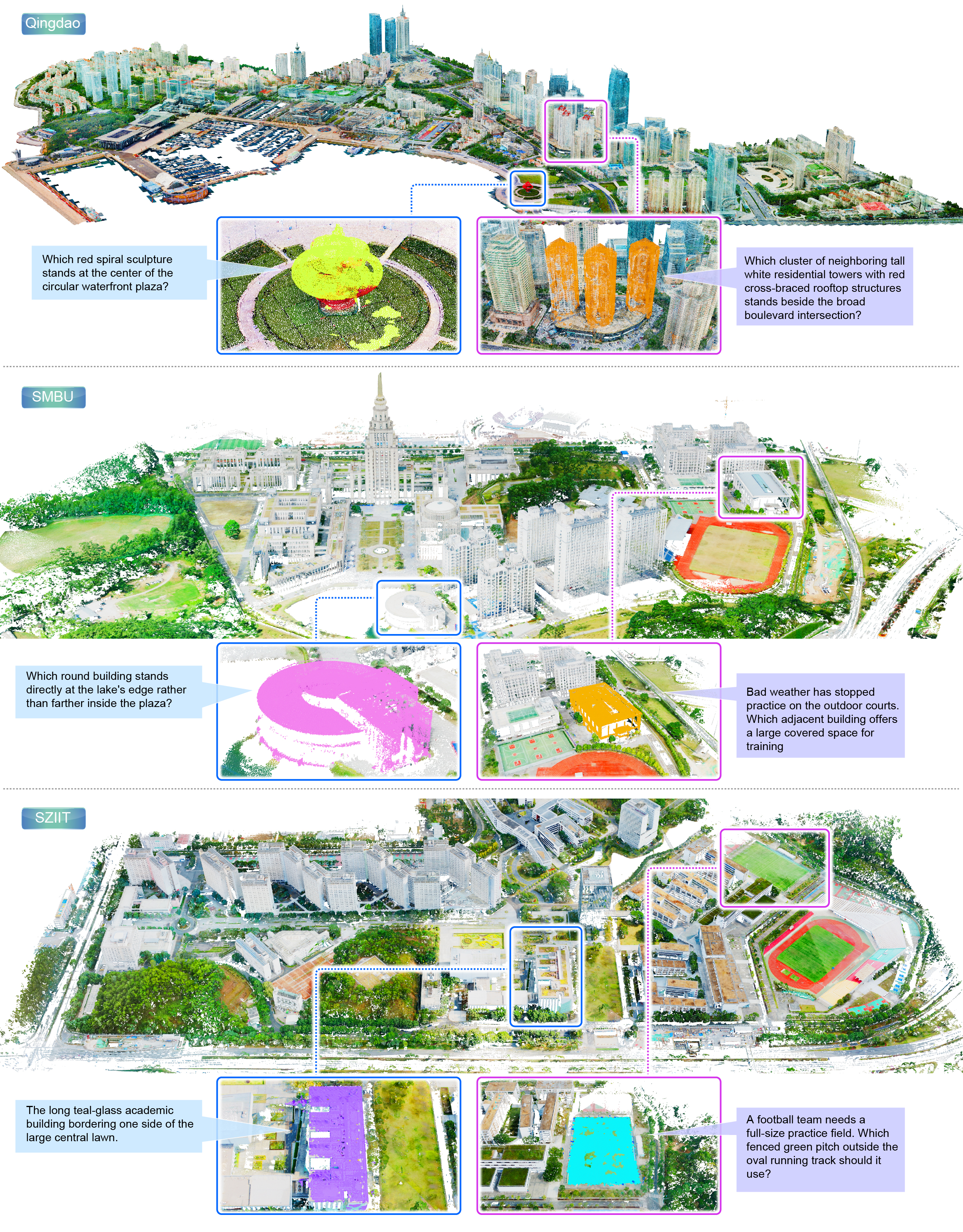}
    \caption{
    Additional qualitative visualizations of language-guided 3D grounding on AeroRef3D.
Examples from Qingdao, SMBU, and SZIIT visualize the recovered target support
on the original scene across different object scales, structures, and query types.
    }
    \label{fig:PC-seg-supp}
\end{figure*}

\begin{figure*}[p]
    \centering
    \includegraphics[width=\textwidth]{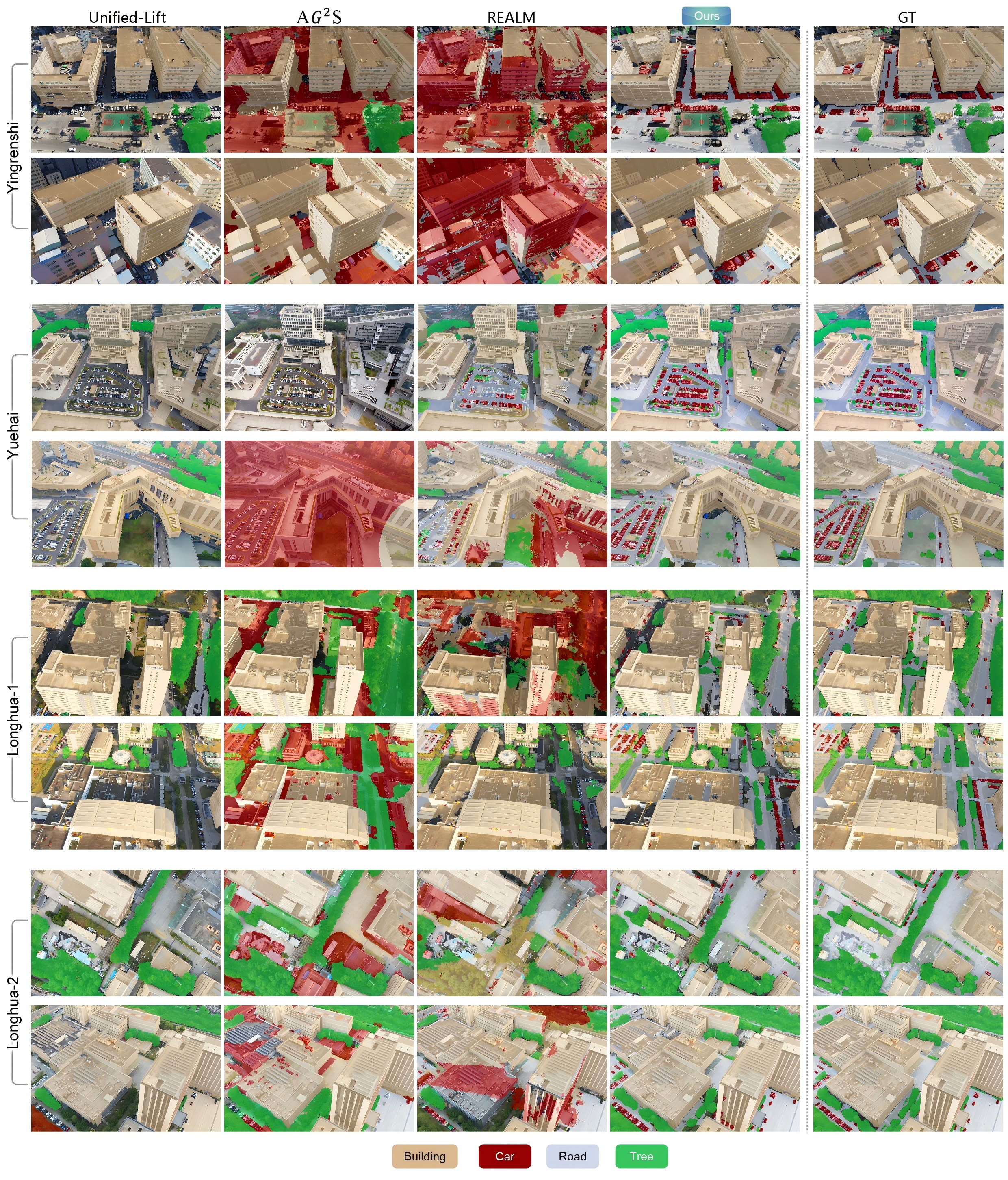}
    \caption{
Qualitative comparison of open-vocabulary semantic segmentation on UrbanBIS. Across Yingrenshi, Yuehai, Longhua-1, and Longhua-2, AeroGround produces more complete class regions and fewer spurious predictions than the compared methods, with results that more closely match the ground truth.
}
    \label{fig:qualitative_urbanbis}
\end{figure*}

\begin{figure*}[p]
    \centering
    \includegraphics[width=\textwidth]{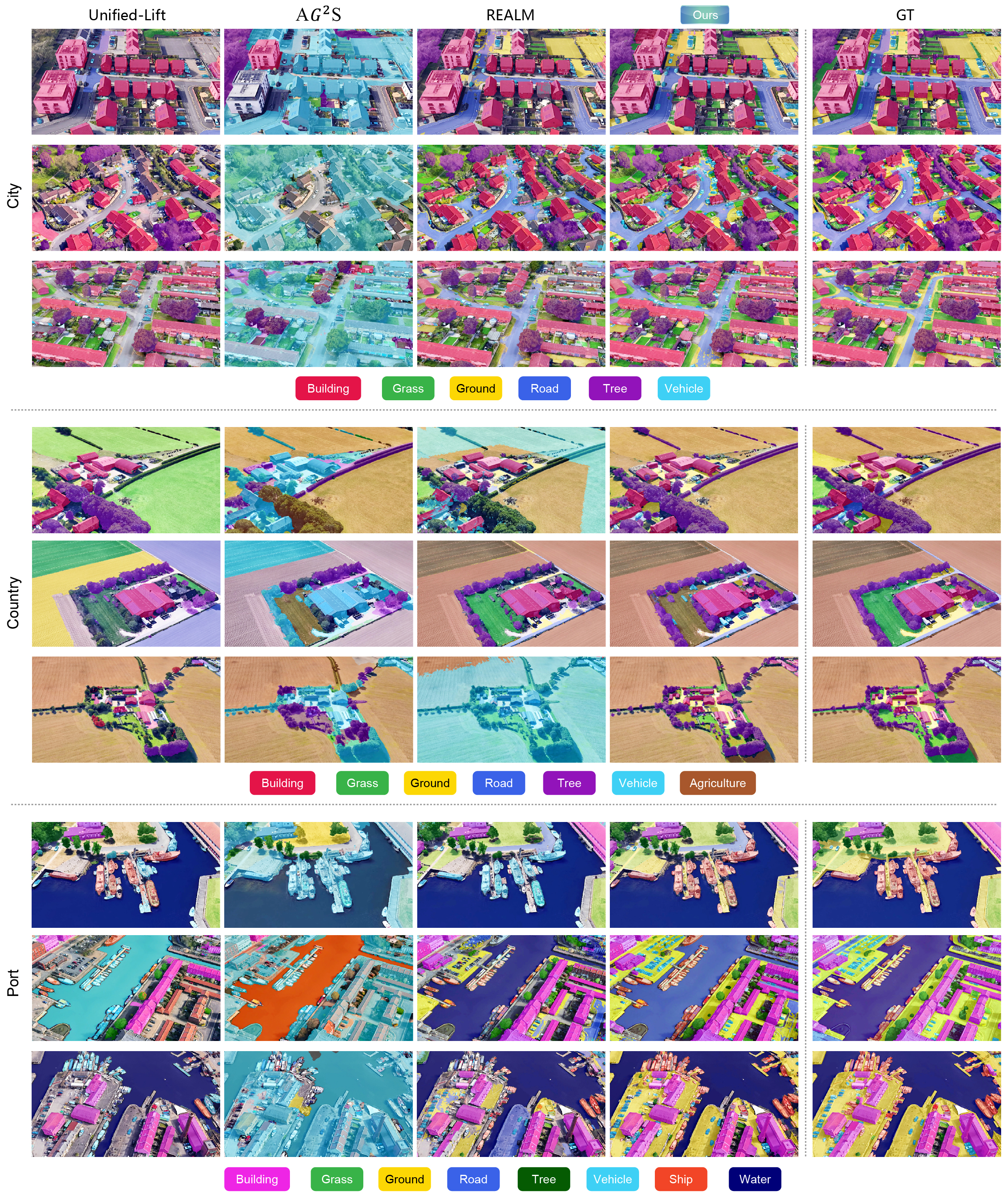}
    \caption{
Qualitative comparison of open-vocabulary semantic segmentation on 3D-AS.
Examples from City, Country, and Port show that AeroGround yields cleaner and
more complete semantic regions that more closely match the ground truth than
the compared methods.
}
    \label{fig:qualitative_3das}
\end{figure*}

\clearpage

\setlength{\abovedisplayskip}{10pt plus 2pt minus 2pt}
\setlength{\belowdisplayskip}{10pt plus 2pt minus 2pt}
\setlength{\abovedisplayshortskip}{6pt plus 1pt minus 1pt}
\setlength{\belowdisplayshortskip}{7pt plus 1pt minus 1pt}
\setlength{\jot}{5pt}
\section{Scene Editing Applications}
\label{sec:scene_editing}
The target Gaussians identified by AeroGround can be used for object removal and appearance editing.
We also demonstrate insertion of generated assets at user-specified locations. Figure~\ref{fig:edit} illustrates these applications. Let $\mathcal{G}_q\subseteq\mathcal{G}$ denote the selected target Gaussians, $E_v$ their projected binary editing mask, and $\mathcal{R}_v(\mathcal{G})$ the RGB rendering of the scene. Unlike the observation masks $M_v$ used for grounding, $E_v$ specifies the editing region.

\begin{figure*}[!htbp]
    \centering
    \includegraphics[width=\textwidth]{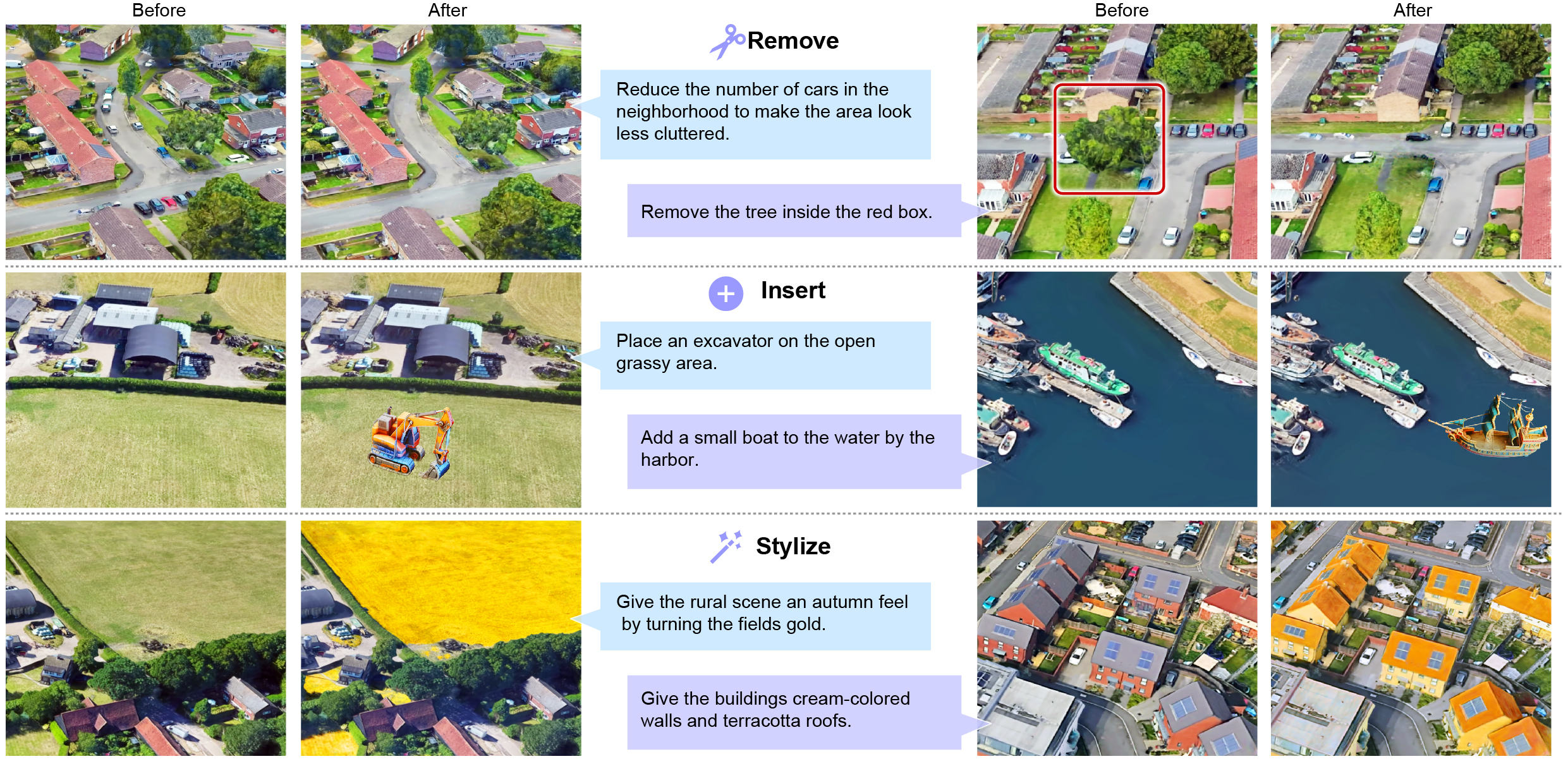}
    \caption{
    Scene editing applications.
    Each example shows the scene before and after editing.
    Top: removing vehicles and a tree.
    Middle: inserting generated excavator and boat assets
    at user-specified locations.
    Bottom: modifying the appearance of fields and buildings.
    }
    \label{fig:edit}
\end{figure*}

\paragraph{Editing supervision.}
For RGB images $X,Y$ and a binary editing mask $E$, we define
\begin{equation}
\begin{aligned}
w_{\beta}(\mathbf{x})
&=E(\mathbf{x})+\beta[1-E(\mathbf{x})],\\
\ell_{\beta}(X,Y;E)
&=\frac{
\sum_{\mathbf{x}}w_{\beta}(\mathbf{x})
\|X(\mathbf{x})-Y(\mathbf{x})\|_1
}{
\max\!\left(\sum_{\mathbf{x}}w_{\beta}(\mathbf{x}),\epsilon\right)
}.
\end{aligned}
\label{eq:editing_pixel_loss}
\end{equation}
Here, $\mathbf{x}$ indexes pixels, $\|\cdot\|_1$ sums absolute
differences over RGB channels, and $\epsilon>0$ prevents division
by zero. The weight $\beta\in[0,1]$ controls supervision outside
the editing region.

\clearpage

\paragraph{Object removal.}
We remove $\mathcal{G}_q$ to obtain $\mathcal{G}^{-}=\mathcal{G}\setminus\mathcal{G}_q$. OSOR-SDXL~\citep{zhou2026osor} produces an inpainted image $J_v^{\mathrm{rm}}$ from each selected original image and its removal mask. We construct the reference
\begin{equation}
T_v^{\mathrm{rm}}
=F_v\odot J_v^{\mathrm{rm}}
+(1-F_v)\odot\mathcal{R}_v(\mathcal{G}^{-}),
\label{eq:removal_reference}
\end{equation}
where $F_v(\mathbf{x})\in[0,1]$ is a per-pixel blending weight:
a value of one uses the inpainted prediction, whereas zero
preserves the rendering after removal.
The operator $\odot$ denotes elementwise multiplication. New Gaussians $\mathcal{G}_{\mathrm{new}}$ are initialized from neighboring retained Gaussians to reconstruct the exposed background. We optimize their geometry, opacity, and appearance using
\begin{equation}
\mathcal{L}_{\mathrm{rm}}
=\mathbb{E}_{v\in\mathcal{V}_{\mathrm{edit}}}
\left[(1-\lambda_{\mathrm{rm}})
\ell_{\beta_{\mathrm{rm}}}(\widehat I_v,T_v^{\mathrm{rm}};E_v)
+\lambda_{\mathrm{rm}}\mathcal{L}_{\mathrm{LPIPS}}^v\right],
\label{eq:removal_optimization}
\end{equation}
where $\mathcal{L}_{\mathrm{LPIPS}}^v$ compares patches within the removal-mask bounding box~\citep{zhang2018unreasonable}, and $\lambda_{\mathrm{rm}}\in[0,1]$ balances pixel and perceptual supervision. All Gaussians in $\mathcal{G}^{-}$ remain fixed. The completed scene is $\mathcal{G}^{-}\cup\mathcal{G}_{\mathrm{new}}$.

\paragraph{Object insertion.}
Given an object description, FLUX.2 Klein 4B~\citep{bfl2026flux2klein} generates a reference image, which TripoSplat~\citep{yan2026generative3dgaussianslearned} converts into a Gaussian asset. We place the asset at a user-specified location and align it with a local supporting plane:
\begin{equation}
\boldsymbol{\mu}'_i=\mathbf{A}(\boldsymbol{\mu}_i-\mathbf{b})+\mathbf{t},
\qquad
\boldsymbol{\Sigma}'_i=\mathbf{A}\boldsymbol{\Sigma}_i\mathbf{A}^{\top}.
\label{eq:insertion_transform}
\end{equation}
Here, $i$ indexes asset Gaussians, $\mathbf{b}$ is the asset's base anchor, $\mathbf{t}$ is its scene placement, and $\mathbf{A}$ combines rotation and scaling. The transformed asset is appended to $\mathcal{G}$ without modifying the original scene Gaussians.

\paragraph{Appearance editing.}
FLUX.2 Klein 4B edits selected scene renderings according to the appearance instruction. Let $J_v^{\mathrm{sty}}$ denote its prediction and $I_v^0=\mathcal{R}_v(\mathcal{G})$ the original rendering. We preserve the reference background by constructing
\begin{equation}
T_v^{\mathrm{sty}}
=E_v\odot J_v^{\mathrm{sty}}+(1-E_v)\odot I_v^0.
\label{eq:style_reference}
\end{equation}
We transfer these changes into the scene by minimizing
\begin{equation}
\mathcal{L}_{\mathrm{sty}}
=\lambda_{\mathrm{sty}}\mathbb{E}_{v\in\mathcal{V}_{\mathrm{edit}}}
\left[\ell_{\beta_{\mathrm{sty}}}(\widehat I_v,T_v^{\mathrm{sty}};E_v)\right],
\label{eq:style_optimization}
\end{equation}
where $\lambda_{\mathrm{sty}}>0$ scales the loss. Only the selected Gaussians' zeroth-order spherical harmonic coefficients are optimized. Geometry, opacity, higher-order coefficients, and all unselected Gaussians remain fixed. The resulting scene supports rendering from novel viewpoints.

\clearpage

\endgroup

\end{document}